\documentclass[sigconf]{acmart}

\usepackage{colortbl}
\usepackage{booktabs}
\usepackage{amsmath}
\usepackage{graphicx}
\usepackage{amsfonts,bm}
\usepackage{multirow}
\usepackage{color}
\usepackage{caption}
\usepackage{mathtools}
\usepackage{enumitem}
\usepackage{makecell}

\setcopyright{none}
\renewcommand\footnotetextcopyrightpermission[1]{}
\begin{document}

\title[Do Embeddings Know the Physical States?]{Do Embeddings Know the Physical States? \\A Benchmark for Representations of Environmental Ecosystems}

\author{Yingda Fan}
\affiliation{%
  \institution{Rutgers University}
  \city{New Brunswick}
  \state{NJ}
  \country{USA}}

\author{Chonghao Qiu}
\affiliation{%
  \institution{Rutgers University}
  \city{New Brunswick}
  \state{NJ}
  \country{USA}}

\author{Rongchao Dong}
\affiliation{%
  \institution{Rutgers University}
  \city{New Brunswick}
  \state{NJ}
  \country{USA}}

\author{Yuan Zhang}
\affiliation{%
  \institution{Independent Researcher}
  \country{}}
\email{fearless_zy@hotmail.com}

\author{Dajun Zhang}
\affiliation{%
  \institution{Carleton University}
  \city{Ottawa}
  \state{ON}
  \country{Canada}}

\author{Runlong Yu}
\affiliation{%
  \institution{University of Alabama}
  \city{Tuscaloosa}
  \state{AL}
  \country{USA}}

\author{Yiqun Xie}
\affiliation{%
  \institution{University of Maryland}
  \city{College Park}
  \state{MD}
  \country{USA}}

\author{Xiaowei Jia}
\affiliation{%
  \institution{Rutgers University}
  \city{New Brunswick}
  \state{NJ}
  \country{USA}}

\renewcommand{\shortauthors}{Fan et al.}

\begin{abstract}
Deep learning-based approaches in scientific modeling, including end-to-end models, self-supervised encoders, and time-series foundation models, use embeddings as compact representations intended to capture the underlying state of a physical system. Yet, whether these embeddings actually preserve the information needed to characterize that state remains largely untested. 
We present a benchmark for frozen embeddings across three environmental systems, including 509 U.S. river basins from CAMELSH (daily, 1985–2024), the ocean from a 3,000-year iCESM climate-model simulation, and soil methane uptake measured at 793 chamber sites worldwide, with most variability occurring across sites. 
Each embedding is tested on (a) predicting the current and
future target, (b) the physics of its decoded state and the predictability of
its latent dynamics, (c) corruption of the embedding or the inputs, and (d)
training constraints on the decoded physics or the latent dynamics. We compare
13 methods, including reconstruction, contrastive (TS2Vec, CEBRA, CoST), and
joint-embedding (JEPA) models and  frozen foundation models (Time-MoE,
Chronos-2).


Our results reveal substantial differences in how well different methods capture the physical states of environmental systems. 
Across the three systems, self-supervised embeddings show limited and system-dependent predictive skill, while high latent predictability does not necessarily translate into useful predictions of physical targets. Decoded states can also violate fundamental physical laws, and some embeddings are sensitive to even modest input or representation noise. Supervised fine-tuning can improve performance, but does not consistently establish an advantage for pretrained representations. In contrast, incorporating physical knowledge during training can improve both predictive skill and physical consistency, particularly when constraints are imposed on decoded physical states. 
Our findings highlight the importance of evaluating scientific embeddings not only by their predictive performance, but also by the physical information they preserve, their robustness, and the consistency of their decoded states.

\end{abstract}


\maketitle

\section{Introduction}
\label{sec:intro}

Machine learning (ML) are increasingly considered as an alternative for traditional physics-based approaches  for modeling and knowledge discovery in environmental science. For example, neural
networks have been widely used to predict weather and climate changes~\cite{lam2023graphcast, bi2023pangu,nguyen2023climax},   river streamflow~\cite{kratzert2018, kratzert2019,
nearing2024},  crop yield~\cite{liu2024knowledge,sun2026retrieval}, 
and greenhouse gas fluxes~\cite{liu2022kgml,cheng2026agroflux}, 
often as well
as or better than traditional physical models. 
In these conventional modeling approaches, a single neural network takes input features (e.g., weather drivers), and learns to predict target variables (e.g., streamflow in hydrology, or future weather in weather forecasting). The model is trained end-to-end and evaluated primarily based on its predictive accuracy on the target variables.

Inside every one of these models, however, there is a \emph{latent embedding}. An
LSTM for streamflow prediction keeps a hidden state that summarizes 
the soil water conditions and other hydrological conditions from historical data. 
A weather model encodes  atmospheric conditions into latent representations before it steps forward in time. 
In other words, the embedding is where the model stores 
the \emph{state of the system}. At the same time, a large family of methods now
produces embeddings in a self-supervised manner without target labels. 
Contrastive
methods such as TS2Vec~\cite{yue2022ts2vec}, CoST~\cite{woo2022cost}, and
CEBRA~\cite{schneider2023cebra}, joint-embedding predictive architectures
(JEPA)~\cite{assran2023ijepa, balestriero2025lejepa}, and time-series
foundation models such as Time-MoE~\cite{shi2025timemoe} and
Chronos-2~\cite{ansari2025chronos2} have all shown some success in generating  
general embeddings that can
be reused for diverse downstream tasks.

This promise is very attractive for scientific problems, as each system often involves many variables and target labels are very sparse. 
But a key question has not been answered: \textit{does a standalone
embedding actually capture the state of the physical system?} End-to-end
models are only scored on their final output, so their internal embeddings are
never checked. Self-supervised methods are usually scored on generic
classification or forecasting targets~\cite{zhang2024self}, not on whether their embeddings
respect the physics of an environmental system. We therefore do not know
whether an embedding keeps the information needed for the current state,
whether it supports forecasts at long lead times, whether the state decoded
from it obeys known physical laws, whether it moves through time in a smooth
and consistent way, or whether it breaks down when the input data are noisy.

In this paper we build a benchmark that answers these questions. We treat an
embedding as a frozen representation and test it with small, separately trained
probes, plus tests performed directly on the embedding space. We use three systems that are very
different from each other. The first is a set of 509 river basins in the
United States from the CAMELSH dataset~\cite{tran2025camelsh}, with daily
weather drivers and streamflow observations from 1985 to 2024.  
We produce one embedding per basin and day in this task.  
The second is a
simulated ocean dataset, from a 3{,}000-year simulation of the isotope-enabled Community Earth
System Model~\cite{brady2019icesm}, where the system evolves on its own, and we
produce one embedding per grid point, depth level, and month. The third is a set
of chamber measurements of soil methane uptake at 793 sites, with monthly
weather and soil drivers from 1984 to 2023 and sparse observations; here most of
the variation lies between sites, and we produce one embedding per site and
month.

Our study is organized around four questions. (a) \emph{Prediction}: How well
does the embedding predict the current state and the future targets? 
 (b) \emph{Representation checks}: Does the state decoded from the
embedding obey physical laws, such as the thermal-wind balance and static
stability in the ocean? And does the embedding change consistently over time
in latent space? 
(c) \emph{Robustness}: Do the results change sharply when the embedding
or the input data are corrupted by noise or missing values? (d)
\emph{Constraints}: 
Given a representation method, does adding a
constraint during representation learning make the embedding better? We test three
constraints: a learnable linear (Koopman-like) model that must predict the next
embedding, the physical laws used in our checks, and a $Q_{10}$ temperature
law on the rate of change of the embedding.

Our main contributions are summarized as follows:
\begin{itemize}[leftmargin=*]
\item A benchmark for {standalone embeddings of environmental time
  series} with a standardized evaluation protocol. 
\item A set of evaluation metrics that go beyond accuracy: forecasts at varying lead times,
  physical laws checked on decoded states, latent-space dynamics (e.g., smoothness,
  TTC, linear predictability), probe-free geometry metrics, and robustness to
  corrupted embeddings and corrupted inputs.
\item A comparison of a diverse set of methods, from simple encoding methods to recent contrastive,
  JEPA, and foundation-model embeddings.
\item A study of the effect of {training-time constraints} (linear dynamics, physical
  laws, and a learnable $Q_{10}$ law) added to three representative methods.
\end{itemize}

The results show clear 
trade-offs. 
On the river
basins, the best self-supervised embedding predicts same-day streamflow with a
median Nash--Sutcliffe efficiency (NSE) of 0.34, below the operational National Water Model (0.62). Frozen foundation
models reach only 0.10 to 0.17. On the ocean modeling task, the ranking of methods changes with the
lead time, and most self-supervised embeddings decode into ocean states that
break the thermal-wind balance and static stability. For methane uptake, no
learned embedding of the drivers clearly beats the raw drivers. 
We also find that an
embedding can be smooth and highly predictable in latent space while being
almost useless for the real task, so latent-space quality alone is not a safe
guide. Finally, constraints help when they are physically meaningful: a water balance
trained without streamflow labels raises the same-day NSE of AE, JEPA, and
CEBRA, 
and decoded-field laws  bring the thermal-wind balance of
JEPA ocean embeddings close to that of the simulated ocean. Linear-dynamics and $Q_{10}$
constraints make embeddings smoother but not more useful.

\section{Related Work}
\label{sec:related}
\paragraph{ML for environmental systems.}
Deep networks are now strong models for many environmental variables. For example, LSTMs
trained on large samples of basins predict daily streamflow better than
calibrated conceptual models~\cite{kratzert2018, kratzert2019}, including in
ungauged basins~\cite{nearing2024}. Global weather and Earth-system models such as GraphCast~\cite{lam2023graphcast}, 
Pangu-Weather~\cite{ bi2023pangu}, 
ClimaX~\cite{nguyen2023climax}, and Aurora~\cite{bodnar2025aurora}
forecast many variables at once. Physics-guided and differentiable models add
physical structure to these networks~\cite{karpatne2017tgds, jia2021pgrnn,
raissi2019pinn, karniadakis2021, shen2023differentiable, willard2022integrating,
karpatne2026kgml},
for example for water temperature and streamflow in river
networks~\cite{chen2022pgmeta}, carbon cycling in
agroecosystems~\cite{liu2024kgml}, and aquatic systems~\cite{yu2025pgfm}. In all of these
works, the model is evaluated by the accuracy of its outputs. Its internal
latent state is not evaluated on its own.

Existing benchmarks have supported much of this progress by fixing the data, the
splits, and the scores. In hydrology, CAMELS~\cite{newman2015, addor2017camels}
and Caravan~\cite{kratzert2023caravan} provide large samples of basins with
forcings, attributes, and streamflow. In weather and climate,
WeatherBench~\cite{rasp2020weatherbench, rasp2024weatherbench2} and
ClimateBench~\cite{watsonparris2022climatebench} define common data and metrics
for data-driven forecasts and climate emulators. Recent benchmarks also cover
wetland methane emissions~\cite{sun2026xmethanewet} and forest carbon
forecasting~\cite{wang2026carbonglobe}, and diagnose where and when
environmental models fail as data and models change over
time~\cite{sun2026evobench}. These benchmarks rank models by
the skill of their outputs against observations or simulations, but 
do not ask
what the models have learned internally. 

\paragraph{Representation learning for time series.}
Self-supervised methods learn embeddings without labels. Reconstruction
methods (autoencoders and VAEs~\cite{kingma2014vae}) compress the input.
Contrastive methods pull together two views of the same sample and push apart
other samples: SimCLR~\cite{chen2020simclr} for general data,
TS2Vec~\cite{yue2022ts2vec} and CoST~\cite{woo2022cost} for time series, and
CEBRA~\cite{schneider2023cebra}, which uses time or an auxiliary variable to
choose positive pairs. Joint-embedding predictive architectures
(JEPA)~\cite{assran2023ijepa} predict the embedding of one part of the data
from another; LeJEPA~\cite{balestriero2025lejepa} adds a simple regularizer
(SIGReg) that keeps the embeddings spread out. Masked models over tabular
fields or variables~\cite{gorishniy2021fttransformer, liu2024itransformer} learn
by filling in hidden inputs. Time-series foundation models, such as
Time-MoE~\cite{shi2025timemoe} and Chronos-2~\cite{ansari2025chronos2}, are
pretrained on very large and diverse collections of series and can be used as
frozen feature extractors. In environmental science, self-supervised learning has
been used for inverse modeling in hydrology~\cite{ghosh2022robust} and for
retrieving relevant environmental context~\cite{luo2025retrieve}, basin
descriptors in global hydrologic models can even be replaced by learned random
vectors~\cite{li2022regionalization}, and foundation models for the field are
reviewed in~\cite{yu2025fmsurvey}.

\paragraph{Model and representation evaluation.}
In scientific domains, accuracy on average is known to be an incomplete test.
Hydrological models are also judged by diagnostic measures, such as the
decomposition of the NSE into correlation, variability, and bias~\cite{gupta2009}
and the bias of the highest flows~\cite{yilmaz2008}, by how they behave in
rare but important periods such as floods~\cite{frame2022extreme} and extreme
water temperatures~\cite{chen2023extreme}, and by how
well they predict at unmonitored sites~\cite{willard2025unmonitored}. Adaptive evaluation methods have also been explored using LLM to mimic expert preferences~\cite{cheng2026llm}. 
Physics-guided studies check whether predictions obey conservation laws and
other known constraints~\cite{jia2021pgrnn, beucler2021enforcing}, and
data-driven Earth system science more broadly calls for models that are
physically consistent and interpretable~\cite{reichstein2019deep}. 
A frozen embedding 
is in a latent abstract space, and these works evaluate 
by decoding the state from the embedding. 

In vision and language, embeddings are routinely evaluated as frozen objects
with linear or small probes~\cite{alain2016probes} and with broad task suites
such as VTAB~\cite{zhai2019vtab} and MTEB~\cite{muennighoff2023mteb}. Time-series
representation papers mostly report classification, anomaly detection, or
forecasting accuracy on generic datasets. No existing benchmark asks whether a
standalone embedding of an environmental system captures the physical state,
obeys physical laws, and behaves well as a dynamical system. Our benchmark
fills this gap. Our latent-space tests are also related to  
Koopman
theory~\cite{lusch2018koopman, proctor2016dmdc, tayal2023koopman}, which looks for coordinates in
which the dynamics are close to linear. 

\section{Benchmark Design}
\label{sec:benchmark}

\begin{figure*}[t]
\centering
\includegraphics[width=\textwidth]{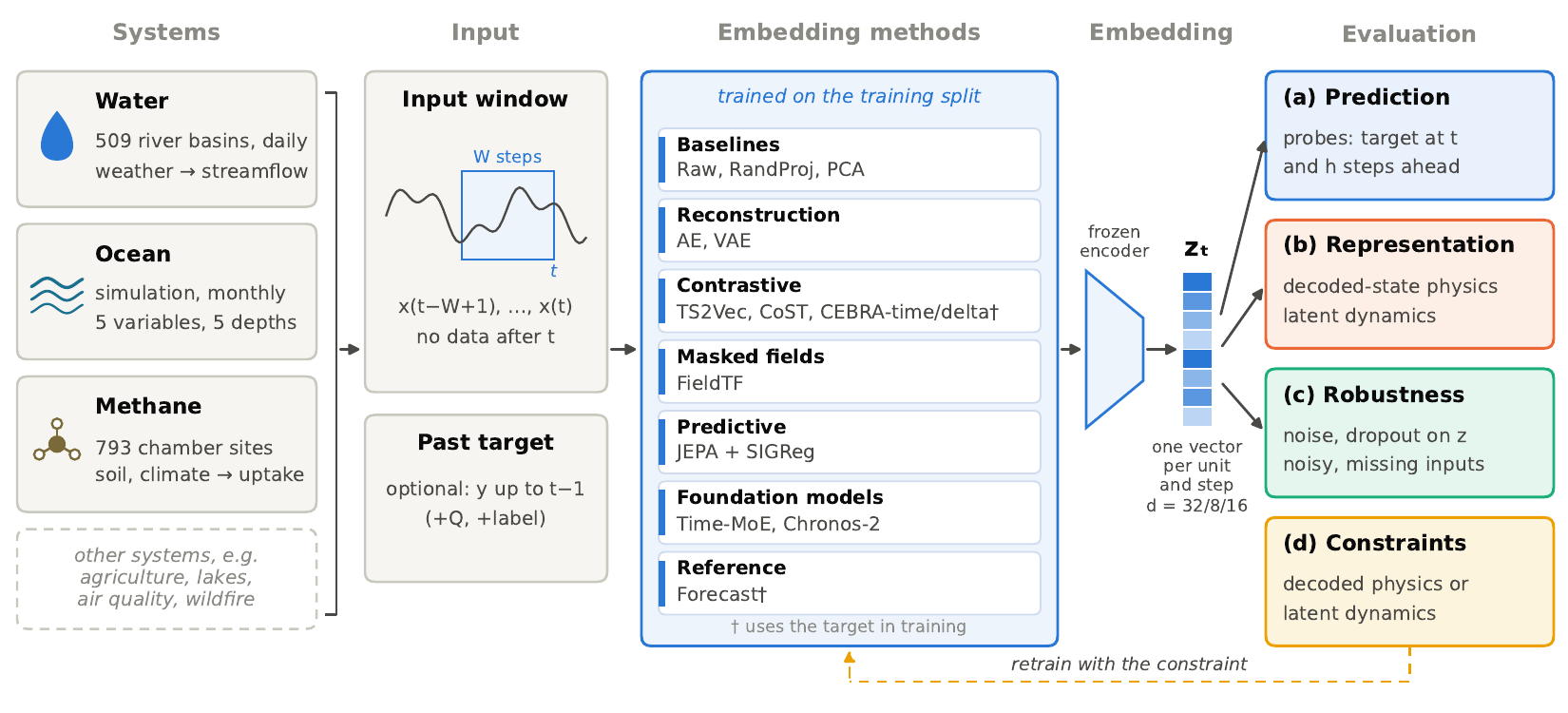}
\caption{Overview of the benchmark. Each method learns an encoder from the
training data only. The frozen encoder gives one embedding $z_t$ per unit (a
basin, or an ocean grid point at one depth) and time step, using only data up
to $t$. The embeddings are then tested in four ways: (a) prediction with small
probes, (b) physical checks of decoded states and latent-space dynamics, (c)
robustness to corrupted embeddings and inputs, and (d) the effect of adding
constraints during training.}
\label{fig:overview}
\end{figure*}

The benchmark treats an embedding as a fixed object. Each method first learns
an encoder from training data only. The encoder is then frozen and applied to
every spatial location (a basin, or an
ocean grid point at one depth) and time step, which gives one vector $z_t$ per location  and time step. All tests below use only these
vectors.
Figure~\ref{fig:overview} summarizes the pipeline.

\subsection{Three environmental systems}

\paragraph{River basins (CAMELS)}
We use 509 basins from CAMELSH~\cite{tran2025camelsh} that have at least 85\%
of daily streamflow observed from 1985 to 2024 and a National Water Model
(NWM) simulation~\cite{nwm}. Each basin has 11 daily weather variables
(precipitation, potential evaporation, air temperature, humidity, pressure,
wind, radiation, and convective variables) and observed streamflow. 
In this ecosystem, streamflow responds to weather forcing over timescales of 
days to months, mediated by processes involving  snow, soil water, and groundwater. We generate one
embedding per basin and day, with dimension $d = 32$. In particular, we consider
two types of embeddings. \emph{Forcing-only} embeddings are computed from the
weather variables and 12 static attributes of the basin (aridity, snow
fraction, mean precipitation and potential evaporation, precipitation
seasonality, mean elevation and slope, forest fraction, sand and clay fractions,
available soil water, and log area), standardized with the statistics of the
training basins and repeated on every day of the window. Attributes computed
from streamflow, such as the baseflow index and mean runoff, are left out. The
two frozen foundation models, which are built for time series, read the weather
variables only. Forcing-only embeddings test whether an embedding can infer the
hidden state of the basin, such as how much water is stored as snow, soil
moisture, and groundwater, only from the weather it has seen and the properties
of the basin, which is the situation in basins without a stream gauge. \emph{Streamflow-informed} embeddings (marked
``+Q'') receive the weather variables and the observed streamflow up to the
previous day, $Q_{t-1}$, but never $Q_t$, and no static attributes. They correspond to forecasting at gauged basins,
where recent observations are available, and are compared with persistence,
which uses $Q_{t-1}$ as the prediction. Both types use the same methods,
encoders, and data splits.

\paragraph{Ocean (iCESM)}
We use 3{,}000 years of monthly output from the isotope-enabled Community Earth
System Model~\cite{brady2019icesm}, on a $96 \times 80$ horizontal grid with
five depth levels from the surface to about 480~m: 5, 85, 165, 268, and 483~m. 
At each grid point and depth
there are five variables: temperature, salinity, and the three velocity
components. This system evolves \emph{on its own}, without external forcing in
our setting. We generate one embedding per grid point, depth level, and month, with
dimension $d = 8$.

\paragraph{Soil methane uptake (chambers)}
We use monthly chamber measurements of the uptake of atmospheric methane by
upland soils at 793 sites around the world, from 1984 to 2023. The measurements
are compiled from published syntheses~\cite{oh2026soilsink, lee2026soilch4data,
virkkala2025abcflux} and quality-controlled: sites whose monthly values were
derived from seasonal averages are removed and implausible coordinates are
corrected. Each site and month has 17 drivers: soil properties (texture in g\,kg$^{-1}$, bulk density in
cg\,cm$^{-3}$, pH given as $10\times$pH, and organic carbon in dg\,kg$^{-1}$),
vegetation and climate type, elevation, the yearly atmospheric CH$_4$ and CO$_2$
concentrations, and monthly precipitation (mm\,month$^{-1}$), radiation
(W\,m$^{-2}$), air temperature ($^\circ$C), vapor pressure (hPa), and soil
moisture (m$^3$\,m$^{-3}$). The drivers are matched to each site by location and
time from a 0.5$^\circ$ gridded data set (ECMWF forcing up to 2018 and
ERA5~\cite{hersbach2020era5} from 2019), except air temperature, which is taken
from the chamber record where it is reported. Uptake is observed in only about a third of the
months, most sites have one or two years of data, and about 70\% of the variance
of uptake lies between sites, so this system depends mostly on site properties
rather than on memory of past weather. We generate one embedding per site and
month, with dimension $d = 16$; window embeddings see the last 12 months of the
Similar with the CAMELS dataset, \emph{driver-only} embeddings see the drivers
alone, and ``+label'' embeddings also receive the observed uptake of the
previous month, $U_{t-1}$, but never $U_t$; they are compared with persistence.

\subsection{Methods}
In this work, we compare 13 different embedding methods 
(Table~\ref{tab:methods}). Each method uses 
the same encoder structure if possible so that
differences come from the training objective rather than from the network. For example, AE, VAE, CEBRA, and JEPA all read the input window with the same one-layer GRU. 
In the following, we introduce these methods in several different categories. 

\begin{itemize}[leftmargin=*]
\item \textbf{Baselines.} \emph{Raw}: the standardized inputs at time $t$ (Raw (single)), or these inputs
concatenated with their mean over the causal window, i.e., the past 365 days for
river basins or the past 12 months for the ocean and methane (Raw). 
\emph{PCA}: principal components of the whole causal window. 
\item \textbf{Reconstruction.} \emph{AE} and \emph{VAE}~\cite{kingma2014vae}
  encode the causal window into $z_t$ and are trained to reconstruct the whole
  window from it. The VAE adds a Gaussian latent with a KL penalty, and its
  embedding is the posterior mean. 
\item \textbf{Contrastive.} \emph{TS2Vec}~\cite{yue2022ts2vec}, whose positive pairs are the representations
of the same time step in two overlapping random crops of the window, and whose
negatives are other time steps of the same sample and other samples at the same
time step; 
\emph{CEBRA-time}~\cite{schneider2023cebra}, whose positive pair is the same unit
one step later 
and whose embeddings lie on the unit
sphere; \emph{CEBRA-delta}, whose positive pair is the sample with the closest
value of an auxiliary variable (same-day streamflow for basins, next month's
state for the ocean, observed uptake for methane), so it is weakly supervised; and \emph{CoST}~\cite{woo2022cost},
which creates two views  of each window (as a positive pair) by random
augmentation (scaling, shifting, and adding noise, each applied with probability
0.5) and splits the embedding into a trend part and a seasonal part: the trend
part (multi-scale causal convolutions) is contrasted in the time domain, 
and the seasonal part (a learnable
Fourier layer) is contrasted on the amplitude and phase of each frequency. 

\item \textbf{Masked field model.} \emph{FieldTF}: an iTransformer~\cite{liu2024itransformer} in which the whole
window (past 365 days in CAMELS or past 12 months in iCESM) of each input variable is one token; during training, a random 40\% of
the variables are hidden (their tokens set to zero) and the model reconstructs
the windows of all variables, and the embedding is the mean of the variable
tokens, projected to $d$ dimensions. 
\item \textbf{Joint-embedding prediction.} \emph{JEPA}: a causal JEPA that
  predicts the embedding of a later time step from the current one, with the
  SIGReg regularizer of LeJEPA~\cite{balestriero2025lejepa}. For CAMELS, the
  predictor is also given a summary of the weather between the two time steps
  (lead times 1, 3, 7, and 30 days), and for methane with the drivers of the
  months in between (1 and 3 months); the ocean modeling task %
  uses lead times of 1 and
  3 months.
\item \textbf{Frozen foundation models.} \emph{Time-MoE}
  (50M)~\cite{shi2025timemoe}, applied to each variable separately because it
  is univariate, and \emph{Chronos-2}~\cite{ansari2025chronos2}, which models all
  variables together. Their features are reduced to $d$ dimensions with PCA fitted
  on training data. 
\item \textbf{Reference.} For CAMELS, \emph{Forecast} is an end-to-end
  forecaster that reads the last 365 days of input 
  and streamflow up to $t-1$ 
  and is trained to predict streamflow on each of the
next seven days ($Q_t, \dots, Q_{t+6}$). Its 32-dimensional hidden state $z_t$ is
used as the embedding. 
For methane, Forecast reads the last 12 months of the 17 drivers together with
the uptake observed in each previous month (with a flag marking months without
an observation), and is trained to predict uptake in the current month and the
next five months ($U_t, \dots, U_{t+5}$), with the loss computed only on months
where uptake was observed. Its 16-dimensional hidden state $z_t$ is used as the
embedding.
\end{itemize}



\subsection{Train-test Splits}
All learning (encoders and probes) uses training data only, and all evaluation scores are computed
from data that no part of the pipeline has seen.
\emph{River basins:} 70\% of basins (356) are used for training, 15\% for
validation, and 15\% (77) are held-out basins; training uses the years 1985--2010, and
testing uses 2011--2024. Test over ``seen'' basins are performed on training basins in the test years;
Test over ``unseen'' basins are performed on held-out basins in all years.
\emph{Ocean:} model years 1--1600 are for training, 1601--2000 for validation
(used only to choose the best checkpoint of each method), and
2001--3000 for testing. In addition, 20\% of the surface grid cells are held
out at every depth and never used in training, to test generalization in space.
\emph{Methane:} for every site with more than one year of data, the latest year
is used for testing and the earlier years for training; sites with a single
year are used for training only. In addition, 20\% of sites
(159) are held out entirely and 10\% (79) are used for validation; Chambers that are very close to each other (coordinates equal to four decimal places) 
are always assigned to the same group. Performance scores on ``seen'' sites are computed using the test years
of the 554 training sites, and ``unseen'' scores use all years of the held-out
sites.

\begin{table}[t]
\centering
\caption{Methods in the benchmark.} 
\label{tab:methods}
\small
\begin{tabular}{lll}
\toprule
Family & Methods & Notes \\
\midrule
Baselines & Raw, RandProj, PCA & no training / linear \\\hline
Reconstruction & AE, VAE & \\ \hline
Contrastive & TS2Vec, CEBRA-time, CoST & \\
 & CEBRA-delta & use target-related vars \\\hline
Masked fields & FieldTF & \\\hline
Predictive & JEPA (+ SIGReg) & \\\hline
Foundation & Time-MoE, Chronos-2 & frozen, pretrained \\\hline
Reference & Forecast (basins, CH$_4$) & use target-related vars \\
\bottomrule
\end{tabular}
\end{table}

\subsection{Tests}
\label{sec:tests}

\paragraph{(a) Target prediction with probes.}
A probe is a small network model trained on frozen embeddings of training data.
For CAMELS (river basin), a linear (ridge) probe and a two-layer MLP probe predict
same-day streamflow $Q_t$ from $z_t$, and a multi-output MLP predicts future
$Q_{t+h}$ for $h = 1, 3, 5, \dots, 29, 30$ days. We report the median over basins
of the Nash--Sutcliffe efficiency (NSE)~\cite{nash1970}. For iCESM (ocean), an MLP
decoder recovers the current five variables from $z_t$ (we report the
root-mean-square error, RMSE, of temperature), and an additional multi-output MLP predicts
the full state 1 to 12 months ahead. We report $R^2$ and the skill over
persistence, $1 - \mathrm{MSE}/\mathrm{MSE}_{\text{persistence}}$, where
persistence uses the state at time $t$ as the forecast. The probes in this task are scored
on near-future test years (2001--2500), far-future years (2501--3000), and
held-out cells. For methane uptake prediction, an MLP predicts same-month uptake $U_t$ from $z_t$ and a
multi-output MLP predicts uptake 1 to 6 months ahead, and we report $R^2$. For seen sites, both probes are early-stopped on the latest training year of
the training sites. For unseen sites, the probes are early-stopped on held-out validation sites. 
As a reference, we use the site mean, which predicts each month of a seen site with the mean uptake of that site in its training years. For ``+label" version, we also use persistence, which predicts $U_t$ with the observed $U_{t-1}$ and is scored only on months where $U_{t-1}$ is observed.

\paragraph{(b) Physical checks.}
For the CAMELS dataset, we use three checks: (i) \emph{Long-term water balance}:
for each basin, the runoff ratio (mean observed streamflow divided by mean precipitation, both in mm/day over 1985--2024) describes how the basin splits precipitation into streamflow and evapotranspiration. Over four decades, the change in stored water (snow, soil moisture, and groundwater) is small compared with these fluxes, so we neglect it, as is common in long-term water-balance analyses~\cite{budyko1974}. 
We average each basin's embeddings over the training
years, fit a linear model from this basin-mean embedding to the runoff ratio on
the training basins, and report its $R^2$ on the held-out basins. A high value
means the embedding encodes how the basin partitions water. (ii) \emph{Seasonal
cycle}: a linear model predicts the day of the year, encoded as its sine and
cosine, from $z_t$; it is fitted on training basins and years and scored on
held-out basins in the test years (mean $R^2$ of the two components). 

For the iCESM ocean dataset, we decode a full three-dimensional field for each test month and
check three laws that the true model output satisfies. We run the same checks on the field
of the next month predicted by the one-month forecast probe. \emph{Thermal-wind
balance}: below the surface mixed layer, the vertical change of horizontal
velocity is set by the horizontal density gradient,
$f\,\partial v/\partial z = -(g/\rho_0)\,\partial\rho/\partial x$ (and the same for
$u$ with $\partial\rho/\partial y$), where density comes from a simplified
equation of state~\cite{roquet2015eos}. 
For each of the three layer pairs below the mixed layer (85--165, 165--268,
and 268--483~m), we compare the two sides of the balance at every grid point
poleward of $15^\circ$ and report $R^2_{1:1} = 1 - \mathrm{Var}(\mathrm{LHS} -
\mathrm{RHS}) / \mathrm{Var}(\mathrm{LHS})$. Because the
balance is only approximate, the true fields score 0.81, 0.84, and 0.67, which serve as the upper-bound for a decoded field. 
\emph{Static stability}: in a stable ocean, potential density (density
referenced to the surface, so that the effect of pressure is removed) does not
decrease with depth. For every grid point and every pair of adjacent depth
levels, we compute potential density from temperature and salinity with the
simplified equation of state, both for the true field and for the decoded
field. We keep only the pairs that are \emph{clearly} stable in the truth,
i.e., where the deeper level is denser by more than 0.05~kg\,m$^{-3}$, and report
the portion of these pairs in which the decoded field is unstable, i.e., where the
deeper level is lighter by more than 0.005~kg\,m$^{-3}$. Restricting the count to
clearly stable pairs avoids counting nearly neutral columns, where any small
decoding error can flip the order. 
\emph{Bounds}:
temperature should not be below freezing. We first verified each law on the true
fields. 

For the methane prediction task, we first checked on the observations which laws hold: within a
site, wetter months take up less methane (Spearman correlation $-0.32$, negative
at 76\% of sites), the apparent $Q_{10}$, estimated from a within-site regression of log uptake on air temperature in months above 0,$^\circ$C, is 1.25, and frozen months take up less
at 86\% of sites. We then test each embedding with counterfactuals: we change one
input, encode the window again with the frozen encoder, and read the change in
predicted uptake from the frozen same-month probe. The checks are (M1) predicted
uptake is not negative; (M2) uptake is proportional to the atmospheric CH$_4$
concentration, so a 2\% increase gives an elasticity of 1, as in the
diffusion--reaction model of soil uptake~\cite{ridgwell1999}; (M3) adding
0.05~m$^3$\,m$^{-3}$ of soil moisture in month $t$ lowers uptake; (M4) a
1\,$^\circ$C warming gives an implied $Q_{10}$ between 1.1 and 2; and (M5) freezing
lowers uptake.

\paragraph{(b) Latent-space dynamics.}
These tests look only at how $z_t$ moves through time. The \emph{chaos ratio}
is the mean distance between consecutive embeddings divided by the mean
distance between random pairs (lower means smoother). \emph{Temporal
transition consistency} (TTC) is the mean cosine similarity between two
consecutive steps, $\cos(z_t - z_{t-1},\ z_{t+1} - z_t)$: a value near 1 means the
embedding keeps moving in the same direction, near 0 means the steps are
unrelated, and negative values mean it jumps back and forth. \emph{Latent
predictability} fits a linear model that predicts $z_{t+1}$ from the last few
embeddings (30 days or 6 months) and reports its skill over persistence.
\emph{Decoded predictability} feeds the predicted $z_{t+1}$ into the target
probe and 
and scores the result against the observed
target at $t+1$. Latent predictability alone can be high for an embedding that
keeps only slow, regular components such as the season; such an embedding is
easy to forecast but its forecast carries little information about the target.
Reading the two tests together separates embeddings that are merely easy to
predict from those that are both easy to predict and informative.


\paragraph{(b) Probe-free metrics.}
We also compute other probe-free metrics that need no training or additional probes. 
Each embedding dimension is first
standardized, so the values are comparable across methods.
\emph{Effective dimension} is the participation ratio of the eigenvalues
$\lambda_i$ of the embedding covariance, $(\sum_i \lambda_i)^2 / \sum_i \lambda_i^2$;
it tells how many directions the embedding actually uses.
\emph{Trustworthiness}~\cite{venna2001trust} checks whether the 10 nearest
neighbors of a point in the embedding are also close in the physical input space; 
a value of 1 means the embedding creates no false neighbors.
\emph{Season agreement of neighbors} compares the season phase of each point with
that of its 10 nearest neighbors in the embedding, relative to random pairs
(1: the neighbors are in the same season; 0: no better than random).
\emph{Season direction} measures whether the seasonal cycle follows the same
direction in the embedding everywhere: for each unit we take the mean
embedding of the warm season minus that of the cold season (June--August and
December--February, swapped in the southern hemisphere) and report the mean
cosine similarity of these vectors across units.
\emph{Key-variable direction} is the same with the mean embedding of the times
with the highest 20\% of a key variable minus that of the lowest 20\%
(streamflow for basins; the temperature anomaly, with the seasonal climatology
removed, for the ocean). 
For the ocean (iCESM) we also add the spatial smoothness over the vertical and horizontal directions. Specifically, we measure 
the mean embedding distance between
neighboring grid points divided by that between random points of the same month
and level. 
These results are included in the Appendix. 

\paragraph{(c) Robustness.}
We use two kinds of corruption. \emph{Embedding corruption}: the same-day MLP
probe trained on clean embeddings is scored on test embeddings with Gaussian
noise of 0.05 to 0.5 standard deviations per dimension, or with 5--30\% of the
entries replaced by the training mean of their dimension (river basins). \emph{Input corruption}: we corrupt the raw inputs and encode them again
with the same frozen encoder: Gaussian noise of 0.1 or 0.3 standard deviations
on every standardized input, or 20\% of time steps missing (all variables set to
the training mean
). Every method sees
exactly the same corruption. Probes trained on clean embeddings are then scored
on the corrupted ones, and we also report how far the embedding drifts 
from the clean embedding 
(i.e., the mean distance to the clean embedding divided by the mean distance
between random pairs).


\section{Adding Constraints During Training}
\label{sec:constraints}

The tests in Section~\ref{sec:tests} only evaluate given embeddings. Here we ask a
practical follow-up question: if we know what a good scientific embedding
should look like, can we explicitly encourage the model to learn such embeddings during training? We take three
representative methods, one from each main family: \textbf{AE}
(reconstruction), \textbf{JEPA} (prediction in latent space), and
\textbf{CEBRA-time} (contrastive). Each method keeps its
own training objective $\mathcal{L}_{\text{method}}$ and gets one extra term:
\begin{equation}
\mathcal{L} = \mathcal{L}_{\text{method}} + \lambda\, \mathcal{L}_{\text{constraint}}.
\end{equation}
In the following, we introduce these constraints.

\subsection{Linear predictability (Koopman-like)}
Koopman theory says that a nonlinear system can behave linearly in the right
coordinates~\cite{lusch2018koopman}. We ask the embedding to be such a
coordinate system. A learnable linear model steps the embedding forward:
\begin{equation}
\hat z_{t+1} = K z_t + c + B u_{t+1},
\end{equation}
where $K$ is a $d \times d$ matrix, $c$ a bias, and $u_{t+1}$ the external input
at the next step. For the river basins, $u$ is the next day's  weather
variables (a Koopman model with control input~\cite{proctor2016dmdc}); the ocean
has no external input, so $B = 0$; for methane, $u$ is the next month's drivers. $K$ starts at the identity, which is the
persistence forecast. Because consecutive windows overlap almost completely,
$z_{t+1}$ is always close to $z_t$, and a one-step loss turns out to be almost
zero from the start. We therefore roll the linear model forward for several
steps and compare it with the encoder's own embeddings at several lead times
$j$ (1, 7, and 30 days for basins; 1 and 2 months for the ocean; 1, 2, and 3 months
for methane):
\begin{equation}
\mathcal{L}_{\text{lin}} = \frac{\sum_j \lVert z_{t+j} - \hat z_{t+j} \rVert^2}
{\sum_j \lVert z_{t+j} - z_t \rVert^2},
\end{equation}
where $\hat z_{t+j}$ applies the linear step $j$ times. The denominator is the
error of persistence, so $\mathcal{L}_{\text{lin}} = 1 - \text{skill}$ of the
linear model. This form cannot be lowered simply by shrinking the embedding.
$K$, $c$, and $B$ are learned together with the encoder.

\subsection{Physical constraints}
These constraints apply the laws from our physical checks during training.

\paragraph{Ocean: laws on the decoded state.}
A decoder maps $z_t$ back to the five variables (for AE we use its own decoder;
JEPA and CEBRA get a small extra decoder trained by reconstruction). To compute
horizontal and vertical derivatives, each training batch also contains
\emph{stencils}: a grid point, its four horizontal neighbors, and the same five
points one level deeper (10 points in total). From the decoded temperature
and salinity we compute density with the simplified equation of
state~\cite{roquet2015eos}, and we add three penalties:
(i) the thermal-wind residual,
$f(v_k - v_{k+1})/\Delta z + (g/\rho_0)\,\partial\bar\rho/\partial x$ and its
$u$ counterpart, using the same centered differences as the evaluation, only
below the mixed layer and away from the equator ($|\text{lat}| > 15^\circ$), and
divided by the variance of the true left-hand side;
(ii) static stability, $\mathrm{ReLU}(\sigma_k - \sigma_{k+1} - 0.005)^2 / 0.05^2$,
where $\sigma$ is potential density; and
(iii) the freezing bound, $\mathrm{ReLU}(T_f(S, z) - T)^2$.
Because an extra decoder itself adds information, JEPA and CEBRA also get a
control run (``dec'') with the decoder but no physical penalty.

\paragraph{River basins: a water balance without streamflow labels.}
We consider the conservation
of water. Two small linear heads read from the embedding a storage
$s_t = 100\cdot\mathrm{softplus}(w_s^\top z_t) \ge 0$ (in mm) and an actual
evaporation $E_t = \mathrm{PET}_t\,\sigma(w_e^\top z_t)$, which can never exceed
potential evaporation. The outflow is computed from storage (like a nonlinear
reservoir in conceptual hydrology models), as $q_t = a\,(s_t/100)^b$, with learnable
$a > 0$ and $b \ge 1$. The constraint asks that storage changes by exactly the
water that enters minus the water that leaves:
\begin{equation}
\mathcal{L}_{\text{phys}} = \frac{1}{\mathrm{Var}(P)}
\Big( s_{t+1} - s_t - \big(P_{t+1} - E_{t+1} - q_{t+1}\big) \Big)^2 ,
\end{equation}
averaged over the steps $(t-1, t)$ and $(t, t+1)$, where $P$ is precipitation.
No observed streamflow is used: the outflow $q$ is a prediction decoded from
the embedding. Making $q$ a function of storage removes a trivial solution in
which storage never changes and outflow simply equals $P - E$ on the same day.
After training we compare $q$ with observed streamflow as a test of whether the
embedding has learned a physically meaningful storage.

\paragraph{Methane: a physical decoder and monotonic responses.}
The physical constraints for this system use the observed uptake and are
weakly supervised. The \emph{physics-structured head} follows the
diffusion--reaction model of soil uptake~\cite{ridgwell1999},
\begin{equation}
\hat U_t = C_{\text{atm}} \sqrt{D_0(T)\, D_r(\theta, \phi)\, k(z_t)} ,
\end{equation}
where $C_{\text{atm}}$ is the atmospheric CH$_4$ concentration,
$D_0(T) \propto ((T + 273.15)/293.15)^{1.75}$ the diffusivity in free air,
$D_r = \varepsilon^{10/3}/\phi^2$ the relative diffusivity of the
soil~\cite{millington1961} with total porosity $\phi$ (from bulk density and
organic carbon) and air-filled porosity $\varepsilon = \phi - \theta$, and only
the oxidation rate $k(z_t) = \mathrm{softplus}(w^\top z_t + b)$ comes from the
embedding. The head is trained on standardized observed uptake. The
\emph{monotonic penalty} trains a small head $g(z)$ on observed uptake and adds
$\mathrm{ReLU}(g(z^{\text{wet}}) - g(z)) + \mathrm{ReLU}(g(z) - g(z^{\text{warm}}))$,
where $z^{\text{wet}}$ and $z^{\text{warm}}$ encode the same window with soil
moisture raised by 0.05~m$^3$\,m$^{-3}$ or, in months above freezing, air
temperature raised by 1\,$^\circ$C. A \emph{head-only} control trains the same
head without the penalty, so that the effect of the labels can be separated
from the effect of the physics. Both physical constraints use $\lambda = 1$.

\subsection{A $Q_{10}$ law on the rate of change}
Many environmental processes, such as respiration, evaporation, and snowmelt,
speed up with temperature, often following a $Q_{10}$ law: the rate is
multiplied by $Q_{10}$ for every 10\,$^\circ$C of warming~\cite{davidson2006q10}.
We treat $z_t$ as the state of the system and $\lVert z_{t+1} - z_t \rVert$ as
its rate of change, and we ask that the change of this rate between neighboring
steps follows the temperature:
\begin{equation}
\frac{\lVert z_{t+1} - z_t \rVert}{\lVert z_t - z_{t-1} \rVert}
= Q_{10}^{(T_{t+1} - T_t)/10}.
\end{equation}
The loss is the squared error of this relation in log space,
\begin{equation}
\mathcal{L}_{Q_{10}} = \Big( \log\lVert z_{t+1} - z_t\rVert - \log\lVert z_t - z_{t-1}\rVert
- \tfrac{T_{t+1} - T_t}{10}\log Q_{10} \Big)^2 ,
\end{equation}
with one learnable $Q_{10}$ shared by the whole embedding (initialized at 2),
so the learned value can be read and interpreted. $T$ is the daily air
temperature for a basin and the monthly air temperature for a methane site. The law is well motivated for basins, where evaporation and snowmelt
depend on temperature, and for soil methane uptake, which rises with temperature in the observations (Section~\ref{sec:tests}). The  $Q_{10}$ law is not applied  to the ocean simulation task.

\begin{table}[t]
\centering
\caption{Streamflow prediction in river basins: median NSE of streamflow predicted from frozen
window embeddings (MLP probe; three seeds). ``Seen'': training basins, test
years; ``unseen'': held-out basins, all years. $h$: lead time in days (seen basins).
$^\dagger$uses streamflow observations in training embeddings.}
\label{tab:camels}
\small
\setlength{\tabcolsep}{4pt}
\begin{tabular}{lccccc}
\toprule
 & \multicolumn{2}{c}{Same day} & \multicolumn{3}{c}{Lead time $h$} \\
\cmidrule(lr){2-3}\cmidrule(lr){4-6}
Embedding & seen & unseen & 1 & 7 & 30 \\
\midrule
\multicolumn{6}{l}{\emph{Forcings + static attributes (Time-MoE, Chronos-2: forcings only)}} \\
Raw & 0.17 & 0.14 & 0.25 & 0.07 & 0.06 \\
PCA & 0.08 & 0.07 & 0.08 & 0.06 & 0.04 \\
AE & 0.16 & 0.11 & 0.13 & \textbf{0.11} & \textbf{0.08} \\
VAE & 0.28 & 0.12 & 0.23 & 0.09 & 0.07 \\
TS2Vec & $-$0.02 & $-$0.12 & 0.00 & $-$0.01 & $-$0.02 \\
FieldTF & $-$0.24 & $-$0.33 & $-$0.16 & $-$0.16 & $-$0.18 \\
CEBRA-time & 0.12 & 0.03 & 0.11 & 0.09 & 0.07 \\
CoST & 0.20 & 0.12 & 0.17 & 0.08 & 0.06 \\
JEPA & \textbf{0.34} & \textbf{0.20} & \textbf{0.31} & 0.10 & 0.07 \\
Time-MoE & 0.10 & 0.07 & 0.13 & 0.02 & 0.00 \\
Chronos-2 & 0.17 & 0.08 & 0.15 & 0.03 & $-$0.01 \\
\midrule
CEBRA-delta$^\dagger$ & 0.56 & 0.46 & 0.42 & 0.08 & $-$0.02 \\
NWM (physical model) & 0.62 & 0.48 & -- & -- & -- \\
\midrule
\multicolumn{6}{l}{\emph{Forcings + streamflow up to $t-1$}} \\
Persistence ($Q_{t-1}$) & 0.64 & 0.73 & 0.28 & $-$0.32 & $-$0.60 \\
Raw+Q & 0.69 & 0.68 & 0.56 & 0.18 & 0.08 \\
AE+Q & 0.22 & 0.22 & 0.18 & 0.13 & 0.08 \\
JEPA+Q & 0.59 & 0.49 & 0.48 & 0.14 & 0.04 \\
CEBRA-delta+Q$^\dagger$ & 0.71 & 0.65 & 0.52 & 0.09 & $-$0.04 \\
Time-MoE+Q & 0.69 & 0.66 & 0.51 & 0.14 & 0.05 \\
Chronos-2+Q & 0.36 & 0.24 & 0.28 & 0.06 & 0.00 \\
Forecast$^\dagger$ & \textbf{0.80} & \textbf{0.76} & \textbf{0.66} & \textbf{0.21} & \textbf{0.10} \\
\bottomrule
\end{tabular}
\end{table}

\begin{table}[t]
\centering
\caption{Performance of predicting flood peaks (CAMELS) using the same-day probe in test years 
(seen / unseen basins). Peak: predicted / observed annual peak. Hit: share of
days above the 95th percentile also predicted above it. FHV: bias of the
highest 2\% of flows (\%). Resp.: Spearman correlation of the embedding's daily
step with the daily flow change (seen basins).}
\label{tab:peaks}
\small
\setlength{\tabcolsep}{3pt}
\begin{tabular}{lcccc}
\toprule
Embedding & Peak & Hit & FHV (\%) & Resp. \\
\midrule
NWM (physical model) & {0.85} / {0.81} & {0.66} / {0.65} & {4} / {10} & -- \\
Raw & 0.39 / 0.39 & 0.14 / 0.18 & $-$44 / $-$39 & 0.36 \\
AE & 0.17 / 0.24 & 0.02 / 0.13 & $-$61 / $-$53 & 0.05 \\
CEBRA-time & 0.19 / 0.23 & 0.02 / 0.07 & $-$62 / $-$58 & 0.15 \\
JEPA & \textbf{0.49 / 0.51} & \textbf{0.28 / 0.26} & \textbf{$-$36 / $-$33} & \textbf{0.34} \\
Time-MoE & 0.35 / 0.50 & 0.16 / 0.32 & $-$39 / $-$24 & 0.23 \\ \hline
AE + water balance & 0.43 / 0.48 & 0.42 / 0.53 & $-$28 / $-$20 & 0.54 \\
JEPA + water balance & \textbf{0.55 / 0.56} & \textbf{0.42 / 0.43} & \textbf{$-$24 / $-$18} & \textbf{0.30} \\
\bottomrule
\end{tabular}
\end{table}

\begin{figure*}[t]
\centering
\includegraphics[width=0.85\textwidth]{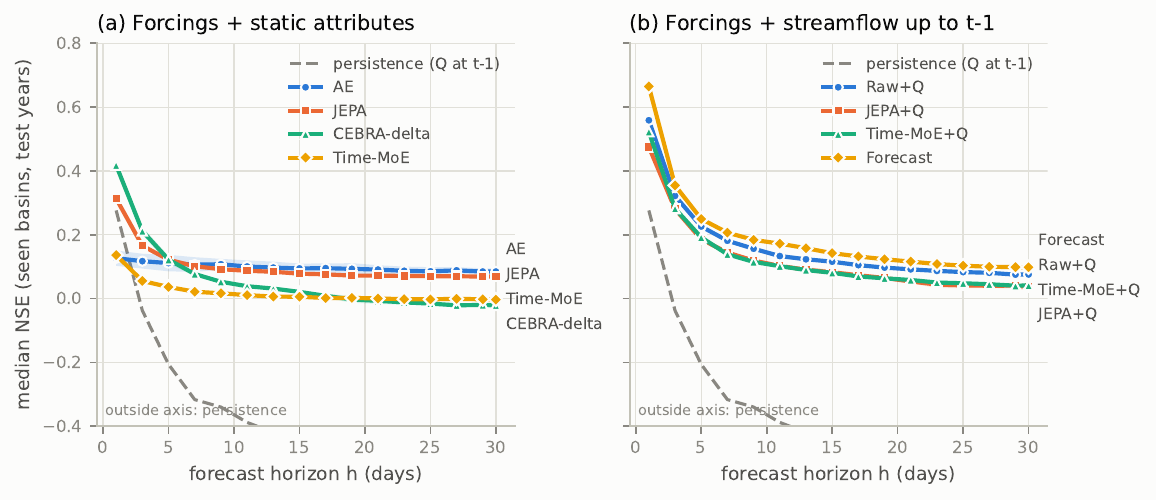}
\caption{River basins (CAMELS): median NSE of streamflow prediction $h$ days ahead, predicted from
the embedding of day $t$ (seen basins, test years; line = mean over three
seeds, band = $\pm$ standard deviation, which is very thin for all methods). 
The dashed line is persistence, which leaves the plotted range after about
12 days. (a) Embeddings of the weather and static attributes (Time-MoE: weather only). (b) Embeddings that also see
streamflow up to the previous day.}
\label{fig:camels_curves}
\end{figure*}

\begin{figure*}[t]
\centering
\includegraphics[width=0.95\textwidth]{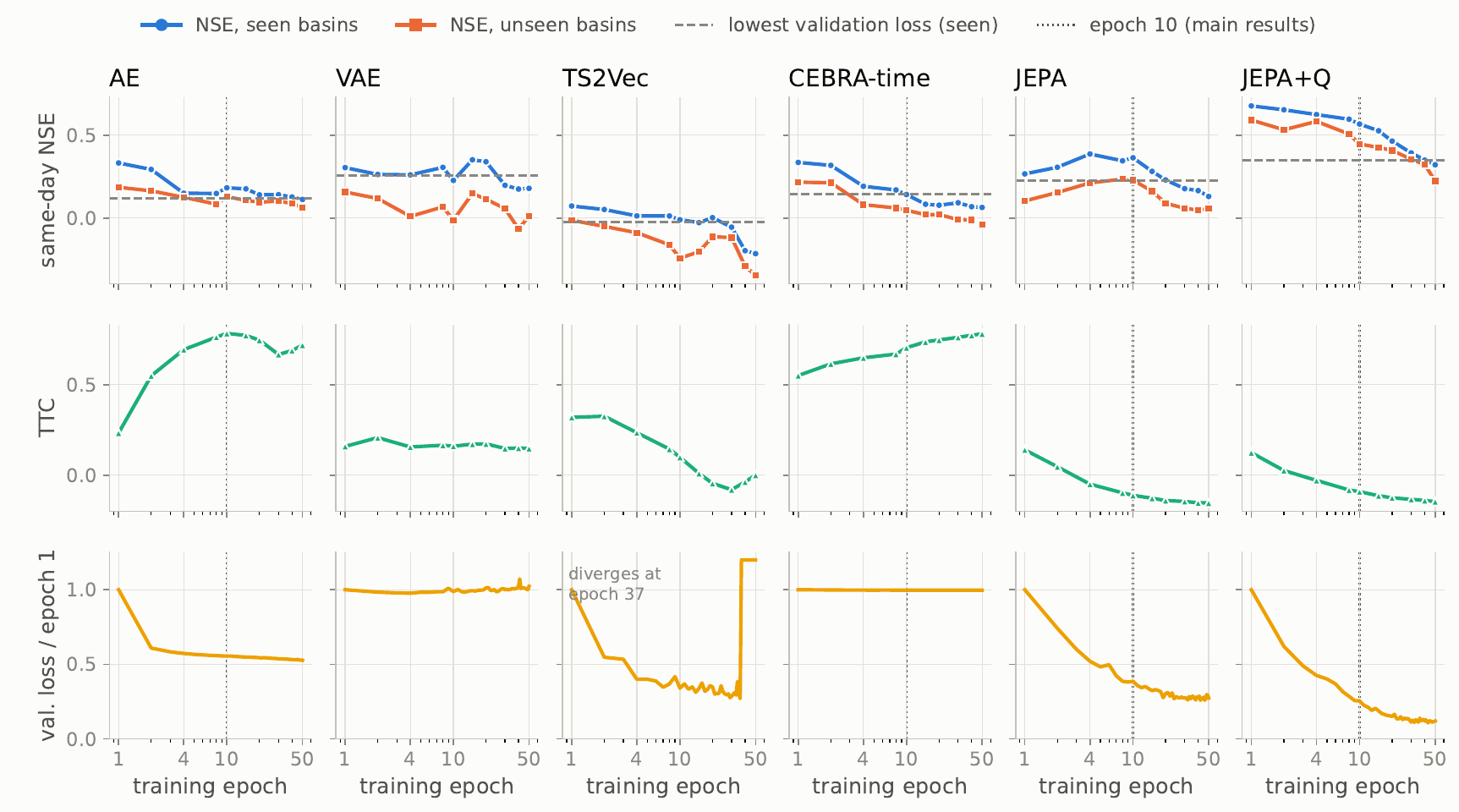}
\caption{River basins: self-supervised embeddings during 50 epochs of training. 
Top: same-day streamflow
NSE of the embeddings saved after 1, 2, 4, 8, 10, 15, 20, 30, 40, and 50 epochs
(the epoch axis is log-scaled). Middle: TTC. Bottom: the method's own validation
loss relative to epoch 1. 
Dashed line: the embedding chosen by the lowest validation loss. Dotted vertical line: the ten-epoch budget used for main results. 
}
\label{fig:epochs}
\end{figure*}
\section{Results}
\label{sec:exp}


\subsection{Predicting the current and future state}

\subsubsection{River basins (CAMELS)}
Table~\ref{tab:camels} shows how well each embedding predicts streamflow using the same-day inputs.
Among self-supervised embeddings, JEPA is best (same-day NSE 0.34), followed by
VAE (0.28), CoST (0.20), and AE (0.16). 
CEBRA-delta
reaches 0.56, but it uses streamflow to choose its
positive pairs, so it is weakly supervised. The other contrastive methods
(CEBRA-time, TS2Vec), masked field modeling, and frozen foundation models perform poorly and recover little
of the river state. 
We observed a similar
order among different methods  when they are tested on unseen basins. 

Figure~\ref{fig:camels_curves} shows the error as the lead time grows.
Without streamflow in the input (Figure~\ref{fig:camels_curves}a), every
embedding loses most of its skill within a week: the NSE is at most 0.11 by
day 7 and at most 0.08 by day 30. The AE keeps a small advantage at long lead
times (0.08 at 30 days), while JEPA and CEBRA-delta, which are better at short
lead times, fall to 0.10 and 0.08 by day 7, and CEBRA-delta reaches NSE$\sim$0 by day 17. This is expected, because future streamflow
depends mostly on future weather, which no embedding of the past can capture.
When streamflow up to $t-1$ is part of the input
(Figure~\ref{fig:camels_curves}b), persistence 
performs well for predicting the
day $t$ (0.64 according to Table~\ref{tab:camels}) but loses skill very quickly (0.28 at one day in forecasting, $-0.32$ at seven
days). The best streamflow-informed embeddings beat persistence from the first
day on: the end-to-end forecaster reaches 0.66 at one day and 0.21 at seven
days, and the simple raw  with streamflow is close behind (0.56 and 0.18).
Time-MoE with streamflow (0.51 at one day) is much better than Time-MoE without
it, which suggests that the foundation model mainly encodes the recent
history of each input series. 

\paragraph{Longer training can make self-supervised embeddings worse.}
To see
how much the training length matters, we train five self-supervised methods
for 50 epochs 
and evaluate
the embedding saved after 1, 2, 4, 8, 10, 15, 20, 30, 40, and 50 epochs
(Figure~\ref{fig:epochs}). For most methods, the embedding becomes \emph{less}
useful the longer it is trained, even though the validation loss of the AE and
JEPA keeps falling. From epoch 1 to epoch 50, same-day NSE on seen basins drops from
0.33 to 0.11 for the AE, from 0.31 to 0.18 for the VAE, from 0.34 to 0.06 for
CEBRA-time, and from 0.68 to 0.32 for JEPA+Q, and unseen basins follow the same
trend. JEPA 
improves until
epochs 4--10 (0.36--0.39) and then falls back to 0.13. TS2Vec performs poorly and
collapses when its loss diverges at epoch 37. At the same time, the AE and
CEBRA-time embeddings become smoother (TTC rises from 0.23 to 0.72 and from 0.55
to 0.78) while their streamflow forecasting skill falls, which is a case of the ``predictable
but useless'' problem (Section~\ref{sec:latent}). 
The common rule of keeping the epoch with the lowest validation loss (using the same pre-training objective) 
does not avoid this. 
For example, with this rule, same-day NSE is 0.12 for the AE,
0.23 for JEPA, and 0.35 for JEPA+Q (dashed lines in
Figure~\ref{fig:epochs}), below the fixed ten-epoch budget (0.16, 0.34, and 0.59 in
Table~\ref{tab:camels}). For the VAE and CEBRA-time, whose validation loss barely
changes, the rule stops early (epochs 3--24 and 8--16) and gives 0.26 and 0.15. This concludes that the training objectives of these
methods are only loosely tied to the information of 
basin states retained in the embeddings. 

\begin{figure*}[t]
\centering
\includegraphics[width=0.85\textwidth]{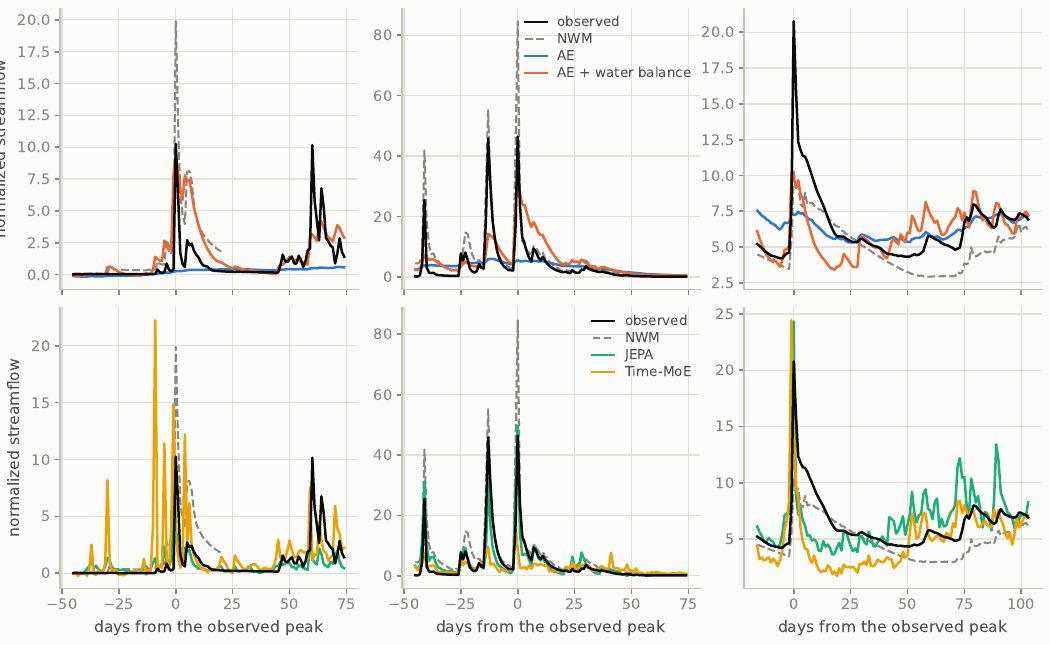}
\caption{Observed and predicted streamflow around the largest test-period peak
of three seen basins. 
Predictions are read from each embedding with the same-day streamflow probe. Top: AE with
and without the water-balance constraint. Bottom: JEPA and Time-MoE. Black:
observed; dashed gray: NWM.}
\label{fig:peaks}
\end{figure*}

\begin{figure*}[t]
\centering
\includegraphics[width=0.8\textwidth]{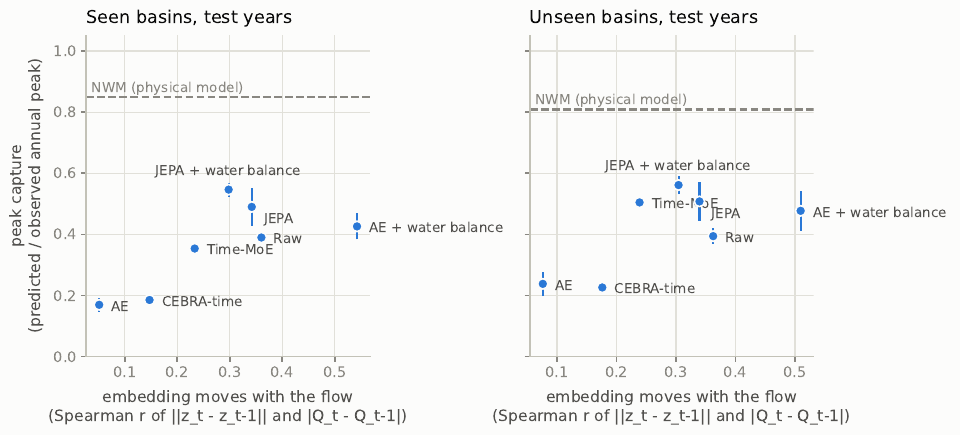}
\caption{Peak capture against how strongly the embedding moves with the flow,
one point per embedding (mean over different seeds; bars: $\pm$ standard
deviation). Dashed line: NWM.}
\label{fig:peak_response}
\end{figure*}

\paragraph{Streamflow peak prediction.}
Average scores can hide how an embedding behaves in rare but important
events. Annual flow peaks are widely used as an indicator of floods, for
example in flood-frequency analysis and flood warning. We therefore look at flow peaks  for several representative embeddings
and the NWM, using the same-day streamflow probe in the test years. For each
basin and calendar year we take the largest observed flow (if it is above the
basin's 90th percentile) and compute the \emph{peak capture}, i.e., the predicted
flow (maximum within $\pm$1 day) divided by the observed peak. We also report
the share of days above the basin's 95th percentile that the prediction also
puts above it, and the bias of the highest 2\% of flows~\cite{yilmaz2008}. To
connect these results with the embeddings themselves, we measure how much the
embedding moves when the flow changes: the Spearman correlation between the
daily step $\lVert z_t - z_{t-1} \rVert$ (dimensions standardized) and the daily
flow change $|Q_t - Q_{t-1}|$.

Every embedding under-predicts floods (Table~\ref{tab:peaks},
Figure~\ref{fig:peaks}). The best embeddings reach only 49--56\% of the observed
peak, against 81--85\% for the NWM, and on seen basins the highest 2\% of flows
are 24--62\% too low. 
Across the seven embeddings in Table~\ref{tab:peaks}, peak capture is higher for embeddings that move more (Figure~\ref{fig:peak_response}): its Spearman correlation with how strongly the embedding reacts to changes in flow is 0.68 on seen and 0.39 on unseen basins, with how much the embedding moves from day to day (chaos ratio) 0.68 and 0.82, and with TTC $-0.39$ (seen basins). 
The AE and
CEBRA-time embeddings move very little from day to day (chaos ratio
below 0.02) and barely change when a flood arrives, so their peaks are flattened
(capture 0.17--0.24). Time-MoE moves more, but not in step with the flow
(correlation 0.23), and it also misses much of the peak (0.35--0.50). 
JEPA reacts quickly to the weather of the current day and captures the largest
share of the peak among the unconstrained embeddings (0.49--0.51).
Adding the water-balance constraint makes the AE embedding react to floods
(correlation 0.05 to 0.54) and raises its peak capture from 0.17 to 0.43 on seen
and from 0.24 to 0.48 on unseen basins, because the embedding must now track
storage, which jumps when heavy rain arrives. One weakness is shared by all methods: 
in 
baseflow-dominated basins, 
the
predicted flow between storms, which is fed mainly by groundwater, is 
much higher than observations. This suggests that slow storage such as groundwater is poorly captured by current embeddings. 

\subsubsection{Ocean (iCESM)}
\begin{figure*}[t]
\centering
\includegraphics[width=0.85\textwidth]{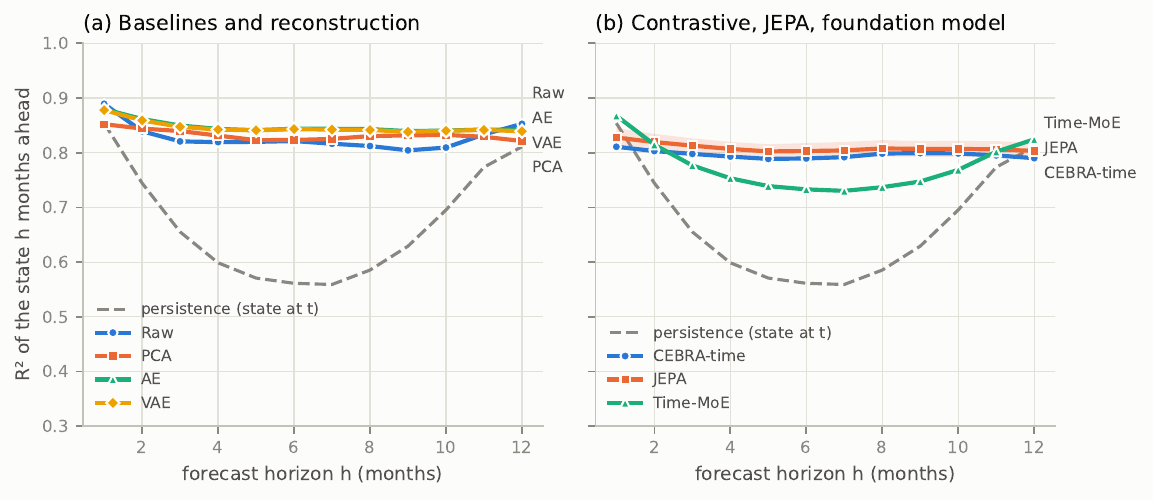}
\caption{Ocean (iCESM): $R^2$ of the full state $h$ months ahead, predicted from the
embedding of month $t$. 
The dashed line is persistence, which drops in the
middle of the year and recovers at 12 months because of the seasonal cycle.}
\label{fig:ocean_curves}
\end{figure*}

Table~\ref{tab:ocean} and Figure~\ref{fig:ocean_curves} report the results on the ocean dataset, and they differ from the CAMELS results above. Persistence is strong at forecasting for one month lead time ($R^2 = 0.85$), falls to 0.56 at six
months, and recovers to 0.81 at twelve months because of the seasonal cycle.
Embeddings that keep the current month (the raw features) decode the current state at the same time step almost perfectly (temperature RMSE 0.03\,$^\circ$C),
while most time-aware embeddings lose this detail (AE 1.1\,$^\circ$C, JEPA
1.3\,$^\circ$C, CEBRA-time 1.8\,$^\circ$C). The ranking also \emph{changes with
the lead time}. At one month, the raw
input (0.21) is best, and several self-supervised embeddings are worse than
persistence (CEBRA-time $-0.40$, JEPA $-0.28$). At three and six months, the
reconstruction embeddings become the best (AE and VAE skill 0.56 and 0.64),
better than the raw input (0.47 and 0.58).
The frozen foundation models perform poorly on this dataset. Time-MoE produces a skill score of 0.07
at one month, and Chronos-2 decodes the current state with an error of
6.5\,$^\circ$C, which is close to the spread of the data itself.
Held-out cells (i.e., unseen locations) follow the same order as the training cells, with slightly
worse performance.

\begin{table}[t]
\centering
\caption{Ocean (window embeddings unless noted): RMSE of the decoded current
temperature, and forecast skill over persistence at lead times of 1, 3, 6, and
12 months (near-future test years), plus 1-month forecast skill on held-out cells.} 
\label{tab:ocean}
\small
\setlength{\tabcolsep}{3.5pt}
\begin{tabular}{lcccccc}
\toprule
 & Reconstruct$_T$ & \multicolumn{4}{c}{Skill, lead time (months)} & Held-out \\
\cmidrule(lr){3-6}
Embedding & ($^\circ$C) & 1 & 3 & 6 & 12 & 1 \\
\midrule
Raw (single) & \textbf{0.03} & 0.14 & 0.29 & 0.33 & 0.15 & 0.11 \\
Raw & 0.04 & \textbf{0.21} & 0.47 & 0.58 & \textbf{0.21} & \textbf{0.19} \\
PCA & 1.55 & $-$0.06 & 0.54 & 0.60 & 0.06 & $-$0.14 \\
AE & 1.09 & 0.13 & \textbf{0.56} & \textbf{0.64} & 0.15 & 0.07 \\
VAE & 1.07 & 0.12 & 0.56 & 0.64 & 0.14 & 0.06 \\
TS2Vec & 0.75 & $-$0.23 & 0.26 & 0.38 & $-$0.03 & $-$0.53 \\
FieldTF & 4.57 & $-$2.23 & $-$0.31 & $-$0.04 & $-$1.41 & $-$2.45 \\
CEBRA-time & 1.77 & $-$0.40 & 0.41 & 0.52 & $-$0.12 & $-$0.61 \\
CoST & 2.23 & $-$1.29 & 0.05 & 0.21 & $-$0.77 & $-$1.51 \\
JEPA & 1.33 & $-$0.28 & 0.45 & 0.55 & $-$0.05 & $-$0.49 \\
Time-MoE & 0.82 & 0.07 & 0.35 & 0.39 & 0.07 & $-$0.06 \\
Chronos-2 & 6.48 & $-$5.89 & $-$1.72 & $-$1.09 & $-$3.86 & $-$5.73 \\
\midrule
CEBRA-delta$^\dagger$ & 0.94 & 0.11 & 0.38 & 0.39 & 0.05 & $-$0.05 \\
\bottomrule
\end{tabular}
\end{table}

\subsubsection{Methane uptake.}
\begin{figure*}[t]
\centering
\includegraphics[width=0.85\textwidth]{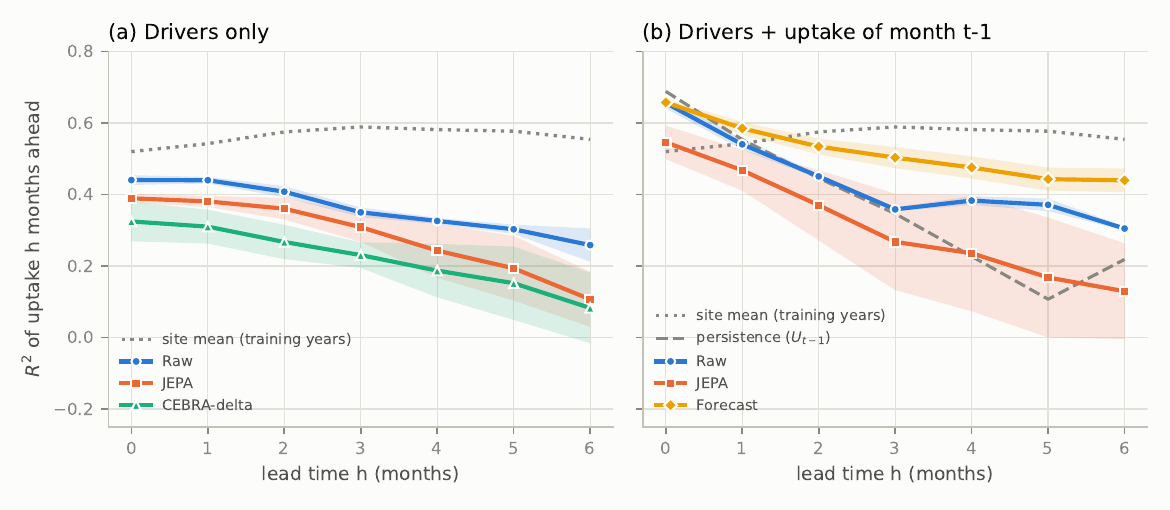}
\caption{Methane: $R^2$ of uptake $h$ months ahead predicted from the embedding of month
$t$ (seen sites, multi-output MLP probe; band = $\pm$
standard deviation over different seeds). Dotted: mean uptake of each site in its
training years; dashed: persistence, scored where $U_{t-1}$ is observed.}
\label{fig:methane_curves}
\end{figure*}

Methane uptake behaves differently as well (Table~\ref{tab:methane},
Figure~\ref{fig:methane_curves}). Most of its variance lies between sites, so a
probe must recognize a site from its local soil and climate properties. 
From the drivers alone, every embedding stays low: the best same-month $R^2$
is 0.40 on seen sites (CEBRA-time, followed by Raw with 0.38 and TS2Vec with
0.33) and at most 0.17 on unseen sites, while the AE (0.01), CoST (0.04), and
FieldTF (0.04) perform very poorly. 
The embeddings that perform best on seen sites
mostly recognize the known sites and do not carry this over to new ones
(CEBRA-time 0.09 and TS2Vec 0.05 on unseen sites). The foundation models  (i.e., Time-MoE and Chronos-2) are
again weak. Adding the observed uptake of the
previous month helps most methods (Raw 0.69 and 0.49, JEPA 0.60 and
0.42, CEBRA-delta 0.58 and 0.46). 
Persistence loses its
skill within a few months (Figure~\ref{fig:methane_curves}b), while CEBRA-time and the
Forecast embedding keep $R^2$ of about 0.5 three months ahead. 
A much simpler reference does better, however: predicting each seen site with its mean uptake in the training years gives $R^2$ of 0.52--0.59 at every lead time (Fig.~\ref{fig:methane_curves}), which is above every driver-only embedding and, from two months on, above every embedding. Most of what the embeddings forecast is therefore which site it is. 

\begin{table}[t]
\centering
\caption{Methane: $R^2$ of uptake predicted from frozen window embeddings
(MLP probe; the largest standard deviation is 0.13 for the
same-month and 0.21 for the lead-time columns). ``Seen'': training sites,
official test years, with probes early-stopped on the latest training year of the
training sites; ``unseen'': held-out sites, with probes early-stopped on
validation sites. $h$: lead time in months (seen sites). $^\dagger$uses uptake observations in
training. } 
\label{tab:methane}
\small
\setlength{\tabcolsep}{4pt}
\begin{tabular}{lccccc}
\toprule
 & \multicolumn{2}{c}{Same month} & \multicolumn{3}{c}{Lead time $h$} \\
\cmidrule(lr){2-3}\cmidrule(lr){4-6}
Embedding & seen & unseen & 1 & 3 & 6 \\
\midrule
\multicolumn{6}{l}{\emph{Drivers only}} \\
Raw & 0.38 & \textbf{0.17} & 0.44 & 0.35 & 0.26 \\
PCA & 0.13 & 0.16 & 0.02 & $-$0.10 & $-$0.28 \\
AE & 0.01 & 0.14 & $-$0.04 & $-$0.07 & $-$0.06 \\
VAE & 0.14 & 0.15 & $-$0.02 & $-$0.08 & $-$0.20 \\
TS2Vec & 0.33 & 0.05 & 0.41 & 0.41 & 0.34 \\
FieldTF & 0.04 & 0.05 & 0.03 & $-$0.04 & $-$0.08 \\
CEBRA-time & \textbf{0.40} & 0.09 & \textbf{0.47} & \textbf{0.50} & \textbf{0.42} \\
CoST & 0.04 & 0.09 & 0.02 & $-$0.03 & $-$0.09 \\
JEPA & 0.29 & 0.15 & 0.38 & 0.31 & 0.11 \\
Time-MoE & 0.21 & 0.15 & 0.04 & $-$0.01 & $-$0.09 \\
Chronos-2 & 0.03 & 0.11 & 0.01 & $-$0.02 & $-$0.05 \\
\midrule
CEBRA-delta$^\dagger$ & 0.29 & 0.16 & 0.31 & 0.23 & 0.08 \\
\midrule
\multicolumn{6}{l}{\emph{Drivers + uptake up to $t-1$ (+label)}} \\
Persistence ($U_{t-1}$) 
& 0.69 & 0.58 & 0.55 & 0.35 & 0.22 \\
Site mean (training years) & 0.52 & -- & 0.54 & 0.59 & 0.55 \\
Raw & \textbf{0.69} & \textbf{0.49} & 0.54 & 0.36 & 0.30 \\
PCA & 0.09 & 0.18 & 0.08 & $-$0.08 & $-$0.28 \\
AE & 0.43 & 0.42 & 0.28 & 0.18 & 0.13 \\
VAE & 0.38 & 0.30 & 0.16 & 0.02 & $-$0.17 \\
TS2Vec & 0.57 & 0.36 & 0.53 & 0.40 & 0.26 \\
FieldTF & $-$0.01 & 0.04 & $-$0.01 & $-$0.06 & $-$0.08 \\
CEBRA-time & 0.52 & 0.27 & 0.52 & \textbf{0.52} & 0.41 \\
CoST & 0.17 & 0.21 & 0.13 & 0.06 & $-$0.03 \\
JEPA & 0.60 & 0.42 & 0.47 & 0.27 & 0.13 \\
Time-MoE & 0.32 & 0.30 & 0.26 & 0.19 & 0.16 \\
Chronos-2 & 0.03 & 0.12 & $-$0.00 & $-$0.00 & $-$0.04 \\
CEBRA-delta$^\dagger$ & 0.58 & 0.46 & 0.50 & 0.44 & 0.37 \\
Forecast$^\dagger$ & 0.67 & 0.43 & \textbf{0.58} & 0.50 & \textbf{0.44} \\
\bottomrule
\end{tabular}
\end{table}

\begin{table*}[t]
\centering
\caption{Supervised fine-tuning for encoders. 
Each cell: frozen embedding / fine-tuned encoder. River basins: median NSE of
same-day streamflow (as in Table~\ref{tab:camels}). Ocean: RMSE of the decoded
current temperature and one-month forecasting skill over persistence (near-future test
years, as in Table~\ref{tab:ocean}). Methane: same-month $R^2$ with MLP probes
(as in Table~\ref{tab:methane}). Fine-tuned: encoder and probe head trained
together on the probe targets with each system's probe rule. Scratch: the
shared GRU encoder trained in the same way from random weights. $^\dagger$uses 
the target in training. }
\label{tab:finetune}
\small
\setlength{\tabcolsep}{4pt}
\begin{tabular}{lcccccc}
\toprule
 & \multicolumn{2}{c}{River basins (NSE)} & \multicolumn{2}{c}{Ocean} & \multicolumn{2}{c}{Methane ($R^2$)} \\
\cmidrule(lr){2-3}\cmidrule(lr){4-5}\cmidrule(lr){6-7}
Embedding & seen & unseen & RMSE$_T$ ($^\circ$C) & skill, 1 month & seen & unseen \\
\midrule
AE & 0.16 / 0.55 & 0.11 / 0.40 & 1.09 / 0.43 & 0.13 / 0.27 & 0.01 / 0.31 & 0.14 / 0.19 \\
VAE & 0.28 / 0.57 & 0.12 / 0.42 & 1.07 / 0.42 & 0.12 / 0.28 & 0.14 / 0.42 & 0.15 / 0.20 \\
TS2Vec & $-$0.02 / 0.47 & $-$0.12 / 0.32 & 0.75 / 0.38 & $-$0.23 / 0.21 & 0.33 / 0.49 & 0.05 / 0.16 \\
FieldTF & $-$0.24 / 0.30 & $-$0.33 / 0.22 & 4.57 / 0.45 & $-$2.23 / 0.26 & 0.04 / 0.13 & 0.05 / 0.08 \\
CEBRA-time & 0.12 / 0.54 & 0.03 / 0.37 & 1.77 / 0.57 & $-$0.40 / 0.24 & 0.40 / 0.37 & 0.09 / 0.17 \\
CoST & 0.20 / 0.43 & 0.12 / 0.39 & 2.23 / 0.58 & $-$1.29 / 0.26 & 0.04 / 0.34 & 0.09 / 0.18 \\
JEPA & 0.34 / 0.55 & 0.20 / 0.42 & 1.33 / 0.41 & $-$0.28 / 0.28 & 0.29 / 0.38 & 0.15 / 0.11 \\
\midrule
CEBRA-delta$^\dagger$ & 0.56 / 0.58 & 0.46 / 0.44 & 0.94 / 0.58 & 0.11 / 0.24 & 0.29 / 0.34 & 0.16 / 0.17 \\
\midrule
Scratch (GRU) & -- / 0.57 & -- / 0.42 & -- / 0.40 & -- / 0.28 & -- / 0.34 & -- / 0.16 \\
\bottomrule
\end{tabular}
\end{table*}

\subsubsection{Fine-tuning the encoders.}
To see how much performance is lost by freezing,
we also fine-tune each self-supervised encoder 
together with the probe head on the probe targets. 
As a control, the shared GRU encoder is trained in
the same way from random weights (scratch). Table~\ref{tab:finetune} shows 
that fine-tuning helps almost every driver-only embedding on river
basins and the ocean tasks. 
In particular, the AE rises from 0.16 to
0.55 on seen basins and FieldTF from $-0.24$ to 0.30, and on the ocean task the
temperature error of every method falls to 0.38--0.58\,$^\circ$C and the
one-month skill rises to 0.21--0.28. 
CEBRA-delta, which already uses streamflow,
gains little on seen basins (0.56 to 0.58) and drops on unseen ones (0.46 to 0.44).
It is also observed that fine-tuning does not change the forecasting performance on long lead times much. 
The methane task gains the least on unseen sites: fine-tuning raises the
seen-site $R^2$ (for example, VAE from 0.14 to 0.42), but with early stopping on
new sites it ends after a few epochs, and no fine-tuned encoder exceeds 0.20 on
unseen sites. 
We can conclude that the choice of
pretraining matters less when labels are available to fine-tune embeddings in these three systems.

\subsection{Physical checks and latent-space dynamics}
\label{sec:latent}

\paragraph{Ocean physics.}
Table~\ref{tab:ocean_phys} checks whether the decoded ocean variables obey physics,
both for the current month, decoded from $z_t$, and for the next month,
predicted from $z_t$ by the one-month forecast probe.
For the current month, we observe that embeddings that keep the current state pass the checks: the raw features give
thermal-wind $R^2$ of 0.81, 0.84, and 0.68, 
and almost no
stability errors. In contrast, most learned window embeddings do not. The AE keeps part of
the balance (0.69 and 0.61 in the upper layers) but already breaks static
stability in 1.3\% of clearly stable layer pairs. CEBRA-time and JEPA fall to
0.27--0.36 in the upper layers and to about zero or below in the deepest pair, and 2.6--3.0\%
of clearly stable layer pairs (in the data) become unstable. Time-MoE keeps
about half of the balance but breaks stability in 3.3\% of the pairs, and
FieldTF and CoST significantly violate both laws.
Forecasting does not repair the physics. For the learned embeddings, the
predicted next month is about as consistent as the decoded current month (AE
0.68, 0.61, and 0.32 with 1.2\% unstable pairs; JEPA 0.32, 0.32, and $-0.08$
with 2.7\%), while the raw features lose part of the balance once they
forecast (0.74--0.75, 0.77--0.78, and 0.58--0.64 with 0.2--0.5\%). CEBRA-time is
the exception: its predicted next month is more consistent than its decoded
current month (0.53, 0.40, and 0.23 with 1.2\%). An embedding that breaks the
physics of the current state therefore also breaks it in its forecasts. 

\begin{table}[t]
\centering
\caption{Ocean physics on decoded fields and latent dynamics. 
TW: thermal-wind $R^2$ for three layer pairs. Stab.:
\% of clearly stable layer pairs decoded as unstable. Current month: field
decoded from $z_t$; next month: field predicted from $z_t$ by the one-month
forecast probe. Truth: the true simulated fields; 
persistence: the true current field used
as the next-month field. TW and Stab.\ come from one run (seed 0); TTC
(temporal transition consistency) and Lat.\ skill: skill of a linear latent
forecaster over persistence.} 
\label{tab:ocean_phys}
\small
\setlength{\tabcolsep}{2.4pt}
\resizebox{\columnwidth}{!}{%
\begin{tabular}{lcccc|cccc|cc}
\toprule
 & \multicolumn{4}{c|}{Current month} & \multicolumn{4}{c|}{Next month} & & \\
Embedding & TW$_1$ & TW$_2$ & TW$_3$ & Stab.\,\% & TW$_1$ & TW$_2$ & TW$_3$ & Stab.\,\% & TTC & Lat.\ skill \\
\midrule
Truth & 0.81 & 0.84 & 0.67 & 0 & 0.82 & 0.84 & 0.67 & 0 & -- & -- \\
Persistence & -- & -- & -- & -- & 0.81 & 0.84 & 0.67 & 0.00 & -- & -- \\
\midrule
Raw (single) & 0.81 & 0.84 & 0.68 & 0.01 & 0.74 & 0.77 & 0.64 & 0.47 & $-$0.10 & 0.17 \\
Raw & 0.81 & 0.84 & 0.68 & 0.01 & 0.75 & 0.78 & 0.58 & 0.22 & $-$0.09 & 0.32 \\
PCA & 0.72 & 0.76 & 0.58 & 0.29 & 0.76 & 0.76 & 0.54 & 0.23 & 0.70 & 0.92 \\
AE & 0.69 & 0.61 & 0.31 & 1.29 & 0.68 & 0.61 & 0.32 & 1.24 & 0.66 & 0.79 \\
VAE & 0.63 & 0.62 & 0.36 & 1.69 & 0.64 & 0.58 & 0.24 & 1.60 & 0.66 & 0.74 \\
TS2Vec & 0.43 & 0.37 & 0.16 & 3.73 & 0.26 & 0.32 & 0.18 & 3.67 & 0.30 & 0.22 \\
FieldTF & $-$0.70 & $-$2.53 & $-$7.11 & 20.8 & $-$0.72 & $-$2.51 & $-$7.21 & 18.8 & $-$0.27 & 0.92 \\
CEBRA-time & 0.36 & 0.27 & $-$0.12 & 2.56 & 0.53 & 0.40 & 0.23 & 1.23 & 0.55 & 0.31 \\
CoST & $-$0.39 & $-$1.06 & $-$1.99 & 14.8 & $-$0.43 & $-$1.27 & $-$2.19 & 13.8 & 0.04 & 0.48 \\
JEPA & 0.35 & 0.35 & $-$0.03 & 3.04 & 0.32 & 0.32 & $-$0.08 & 2.71 & 0.64 & 0.68 \\
Time-MoE & 0.47 & 0.52 & 0.35 & 3.35 & 0.44 & 0.50 & 0.28 & 3.22 & $-$0.21 & 0.15 \\
\bottomrule
\end{tabular}}
\end{table}

\paragraph{River-basin physics.}
Window embeddings recover the seasonal cycle well (day-of-year predictive $R^2$ between
0.39 and 0.98, above 0.7 for most methods), except CEBRA-delta (0.16), whose
streamflow-based positive pairs mix days from different seasons that have similar
flow. The long-term water balance is recovered best by CoST and the AE (runoff-ratio
$R^2$ of 0.59 and 0.58 on held-out basins), and worst
by TS2Vec (0.41) and the VAE (0.50).

\paragraph{Methane physics.}
Table~\ref{tab:methane_phys} applies the counterfactual checks. Predicted uptake
is rarely negative (at most 10\% of months; M1 in Section~\ref{sec:tests}), and freezing lowers it for most embeddings (M5).
However, no embedding makes uptake proportional to the atmospheric CH$_4$ concentration
(M2). 
One possible reason is that the encoders and probes use it
as a year indicator rather than as a driver as this concentration rises every year. 
More soil moisture lowers the predicted uptake in 59–85\% of months for most embeddings, but in only 39\% of months for the AE.
Warming lowers the predicted uptake ($Q_{10} < 1$) in 26--89\%
of months for PCA, the AE, CEBRA-time, CoST, FieldTF, JEPA, Chronos-2, and
CEBRA-delta. TS2Vec passes the most checks (3.3 of five on average), followed by
Raw, Chronos-2, and CEBRA-delta (3.0). Within a site, the predicted uptake falls
with soil moisture about as strongly as in the observations for most embeddings
(median correlation $-0.24$ to $-0.37$, against $-0.33$), while CEBRA-time and
FieldTF almost lose this relationship ($-0.15$ and $-0.12$). 
PCA and FieldTF have the most predictable latent dynamics  but are weak embeddings for predicting uptake.

\begin{table}[t]
\centering
\caption{Methane: counterfactual physical checks of driver-only window
embeddings (frozen same-month MLP probe early-stopped on the latest training
year of the training sites; observed test months of seen and unseen sites).
M1: share of negative predicted uptake. M2: elasticity of uptake to atmospheric
CH$_4$ (theory 1). M3: share of months where 0.05~m$^3$\,m$^{-3}$ more soil
moisture lowers uptake. M4: median implied $Q_{10}$ and share with $Q_{10} < 1$
(months above 0\,$^\circ$C). M5: share where freezing lowers uptake. $\rho$:
median within-site Spearman correlation of predicted uptake with soil moisture. 
Pass: checks passed out of five (mean over different seeds).}
\label{tab:methane_phys}
\small
\setlength{\tabcolsep}{2.6pt}
\resizebox{\columnwidth}{!}{%
\begin{tabular}{lcccccccc}
\toprule
Embedding & M1 & M2 & M3 & $Q_{10}$ & $Q_{10}{<}1$ & M5 & $\rho$ & Pass \\
\midrule
Raw & 0.08 & 4.5 & 0.68 & 1.18 & 0.03 & 0.97 & $-$0.37 & 3.0 \\
PCA & 0.10 & $-$4.4 & 0.61 & 1.02 & 0.26 & 0.76 & $-$0.26 & 2.0 \\
AE & 0.02 & $-$2.4 & 0.39 & 1.01 & 0.27 & 0.72 & $-$0.24 & 2.7 \\
VAE & 0.07 & $-$2.4 & 0.71 & 1.04 & 0.22 & 0.81 & $-$0.29 & 2.3 \\
TS2Vec & 0.05 & 2.0 & 0.65 & 1.13 & 0.18 & 0.87 & $-$0.29 & 3.3 \\
FieldTF & 0.01 & $-$1.4 & 0.85 & 0.96 & 0.89 & 0.16 & $-$0.12 & 2.0 \\
CEBRA-time & 0.04 & 5.5 & 0.68 & 0.99 & 0.53 & 0.47 & $-$0.15 & 2.0 \\
CoST & 0.03 & $-$0.5 & 0.71 & 1.01 & 0.49 & 0.56 & $-$0.35 & 2.7 \\
JEPA & 0.06 & $-$3.3 & 0.66 & 1.03 & 0.33 & 0.68 & $-$0.33 & 2.0 \\
Time-MoE & 0.05 & $-$3.6 & 0.59 & 1.08 & 0.19 & 0.88 & $-$0.27 & 2.3 \\
Chronos-2 & 0.00 & 0.0 & 0.62 & 1.01 & 0.47 & 0.64 & $-$0.31 & 3.0 \\
\midrule
CEBRA-delta$^\dagger$ & 0.04 & 7.5 & 0.69 & 1.07 & 0.33 & 0.73 & $-$0.32 & 3.0 \\
\bottomrule
\end{tabular}}
\end{table}

\paragraph{Temporal transition consistency.}
TTC separates embeddings that move steadily through time from embeddings that
jump back and forth. The raw inputs have slightly negative TTC
(about $-0.1$). 
Time-aware embeddings such as PCA, AE, and CEBRA-time move much more consistently.
JEPA behaves
differently in the two systems ($-0.11$ for basins, 0.64 for the ocean). This is mostly
because the basin JEPA is aware of the input at every step,  making it less dependent on maintaining a consistent latent trajectory. 
The two frozen foundation models differ: Time-MoE has negative TTC
in both systems ($-0.24$ for basins, $-0.21$ for the ocean), while Chronos-2 is
positive (0.22 for basins, 0.40 for the ocean).

Smooth and predictable latent dynamics, however, are \emph{not} enough. The
clearest examples are PCA and FieldTF. Their embeddings are very
easy to forecast with a linear model, 
yet they are among the worst embeddings for the
real predictive task (same-day streamflow NSE 0.08 and $-0.24$; ocean one-month skill
$-0.06$ and $-2.23$). Feeding their future predicted embeddings into the streamflow
probe gives no skill (decoded NSE $-0.10$ and $-0.40$). 
An embedding can be predictable
because it keeps only the slow, easy part of the signal, such as the season.

\subsection{Robustness}

\begin{figure*}[t]
\centering
\includegraphics[width=0.9\textwidth]{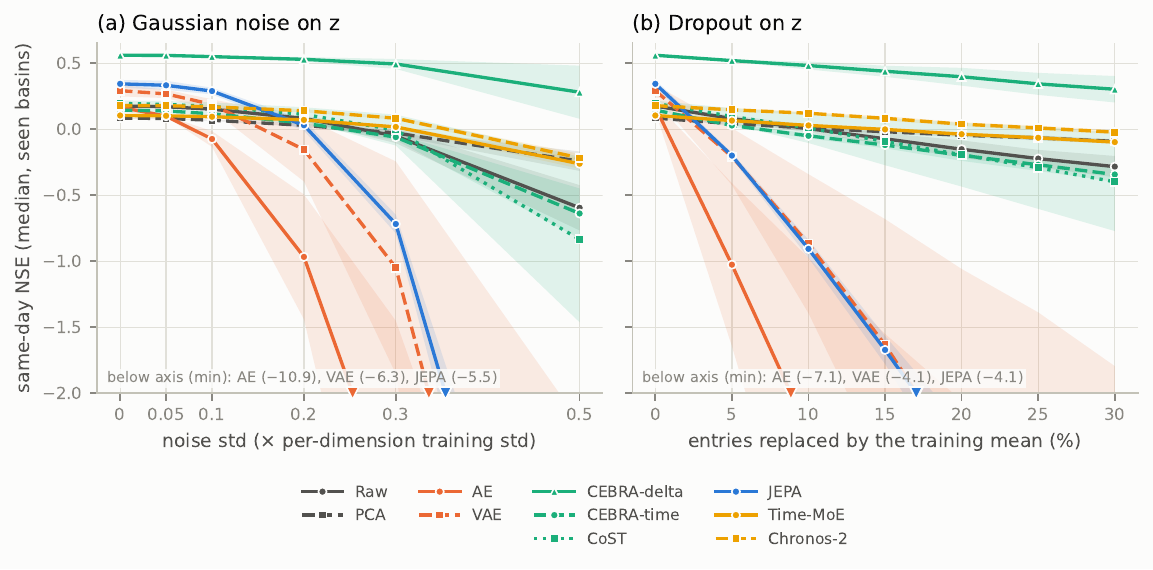}
\caption{River basins: same-day streamflow NSE of frozen window embeddings under
(a) Gaussian noise of 0.05--0.5 standard deviations per dimension and (b)
5--30\% of the entries replaced by the training mean of their dimension (MLP
probe trained on clean embeddings; seen basins; mean $\pm$1 standard deviation
over three seeds).} 
\label{fig:robust_sweep}
\end{figure*}

\paragraph{Corrupted embeddings.}
Adding noise to the embedding itself shows how fragile the mapping from
embedding to target is, that is, whether nearby points in the embedding space give similar predictions. Methods are shown to have different levels of robustness against such noise corruption 
(Table~\ref{tab:robust}, Figure~\ref{fig:robust_sweep}). The same-day MLP probe
is trained once on clean embeddings and then scored on test embeddings with
Gaussian noise of 0.05 to 0.5 standard deviations per dimension, or with
5--30\% of the entries replaced by the training mean of their dimension. The AE
breaks down even under small noise. 
The VAE and JEPA hold up to about 0.1 standard deviations
and then fall quickly (JEPA 0.34 to $-0.72$ at 0.3 and $-5.46$ at 0.5). The raw features, CEBRA-time, and CoST hold up to about 0.2 standard deviations and then
fall ($-0.60$ to $-0.84$ at 0.5). PCA, the foundation models, and CEBRA-delta
degrade slowly; CEBRA-delta still reaches 0.28 at 0.5 standard deviations. 
We also observe that AE becomes much worse with dropout, which suggests that 
AE may 
keep important information in small differences along a few directions, and thus could be easily affected by noise. 

\begin{table}[t]
\centering
\caption{Robustness test by perturbing embeddings in the river basins dataset (CAMELS): 
same-day streamflow
NSE (MLP probe trained on clean embeddings; seen basins) on clean embeddings,
embeddings with Gaussian noise (0.1, 0.3, and 0.5 std per dimension), and
embeddings with 10, 20, or 30\% of the entries replaced by the training mean of
their dimension. Mean NSE scores are computed  over different seeds; 
AE and VAE vary strongly between seeds
under strong corruption (standard deviation up to 5.6 and 4.1), all other
standard deviations are at most 0.7. All levels: Figure~\ref{fig:robust_sweep}.}
\label{tab:robust}
\small
\setlength{\tabcolsep}{3pt}
\begin{tabular}{lccccccc}
\toprule
 & & \multicolumn{3}{c}{Noise (std)} & \multicolumn{3}{c}{Dropout} \\
\cmidrule(lr){3-5}\cmidrule(lr){6-8}
Embedding & Clean & 0.1 & 0.3 & 0.5 & 10\% & 20\% & 30\% \\
\midrule
Raw & 0.17 & 0.15 & $-$0.05 & $-$0.60 & 0.00 & $-$0.15 & $-$0.28 \\
PCA & 0.08 & 0.07 & $-$0.03 & $-$0.24 & 0.01 & $-$0.05 & $-$0.09 \\
AE & 0.17 & $-$0.07 & $-$2.92 & $-$10.9 & $-$2.29 & $-$4.83 & $-$7.13 \\
VAE & 0.29 & 0.19 & $-$1.05 & $-$6.34 & $-$0.87 & $-$2.52 & $-$4.10 \\
CEBRA-time & 0.14 & 0.12 & $-$0.06 & $-$0.64 & $-$0.05 & $-$0.20 & $-$0.34 \\
CoST & 0.19 & 0.17 & $-$0.01 & $-$0.84 & 0.01 & $-$0.19 & $-$0.40 \\
JEPA & \textbf{0.34} & \textbf{0.29} & $-$0.72 & $-$5.46 & $-$0.91 & $-$2.48 & $-$4.07 \\
Time-MoE & 0.10 & 0.09 & 0.02 & $-$0.26 & 0.03 & $-$0.04 & $-$0.10 \\
Chronos-2 & 0.18 & 0.17 & \textbf{0.08} & \textbf{$-$0.22} & \textbf{0.12} & \textbf{0.04} & \textbf{$-$0.02} \\
\midrule
CEBRA-delta$^\dagger$ & 0.56 & 0.55 & 0.49 & 0.28 & 0.48 & 0.40 & 0.30 \\
\bottomrule
\end{tabular}
\end{table}

\paragraph{Corrupted inputs.}
We  also corrupt the inputs, encode them again with the frozen
encoder, and score them with the probes trained on clean data
(Table~\ref{tab:robust_input}). For the river basins, small input noise
(0.1 standard deviations) changes almost nothing, and even noise of 0.3 lowers
the one-day NSE by at most 0.03 for all learned encoders. Missing days hurt
more: with 20\% days of input missing, NSE drops by 0.02--0.10 for most methods. The
frozen foundation models react most strongly. 

The ocean shows a clear trade-off between precision and robustness.
Embeddings that copy the current month (the raw features) decode the current
state best on clean data, but they pass the noise straight through: with noise
of 0.3 standard deviations, the temperature error grows from 0.04 to
2.1\,$^\circ$C. Window embeddings from AE, VAE, and PCA, which summarize twelve
months, are much less affected (AE: 1.03 to 1.28\,$^\circ$C), and they keep most
of their three-month forecasting skill even with 20\% of months missing (AE 0.55 to 0.35),
while the raw window falls to 0.21 and Time-MoE to $-0.38$.

\begin{table}[t]
\centering
\caption{
Robustness test by perturbing inputs. Inputs are
corrupted, re-encoded with the same frozen encoder, and scored with probes
trained on clean embeddings. Basins: NSE of streamflow one day ahead (seen
basins) and drift with 20\% of days missing. Ocean: skill three months ahead.
N0.1 / N0.3: Gaussian noise of 0.1 / 0.3 std; M: 20\% of time steps missing.}
\label{tab:robust_input}
\small
\setlength{\tabcolsep}{2.6pt}
\resizebox{\columnwidth}{!}{%
\begin{tabular}{lccccc|cccc}
\toprule
 & \multicolumn{5}{c|}{River basins, NSE ($h=1$)} & \multicolumn{4}{c}{Ocean, skill ($h=3$)} \\
Embedding & clean & N0.1 & N0.3 & M & drift & clean & N0.1 & N0.3 & M \\
\midrule
Raw & 0.26 & 0.25 & 0.21 & 0.18 & 0.15 & 0.47 & 0.46 & 0.42 & 0.21 \\
PCA & 0.07 & 0.07 & 0.07 & 0.06 & 0.16 & 0.53 & 0.53 & 0.51 & 0.36 \\
AE & 0.15 & 0.14 & 0.14 & 0.09 & 0.09 & 0.55 & 0.55 & 0.53 & 0.35 \\
VAE & 0.20 & 0.20 & 0.18 & 0.15 & 0.09 & 0.55 & 0.55 & 0.53 & 0.35 \\
CEBRA-time & 0.12 & 0.12 & 0.11 & 0.10 & 0.15 & 0.41 & 0.41 & 0.38 & 0.22 \\
CoST & 0.17 & 0.17 & 0.16 & 0.12 & 0.15 & 0.19 & 0.18 & 0.09 & $-$0.46 \\
JEPA & 0.32 & 0.32 & 0.30 & 0.25 & 0.15 & 0.44 & 0.44 & 0.39 & 0.09 \\
Time-MoE & 0.14 & 0.13 & 0.12 & 0.07 & 0.48 & 0.34 & 0.31 & 0.21 & $-$0.38 \\
Chronos-2 & 0.15 & 0.14 & 0.08 & $-$0.16 & 0.72 & $-$1.68 & $-$1.89 & $-$2.08 & $-$2.34 \\
\midrule
CEBRA-delta$^\dagger$ & 0.42 & 0.42 & 0.41 & 0.32 & 0.20 & 0.37 & 0.34 & 0.10 & $-$0.19 \\
\bottomrule
\end{tabular}}
\end{table}


\subsection{Effect of training constraints}
We add each constraint of Section~\ref{sec:constraints} to AE, JEPA, and
CEBRA-time and run the full benchmark on the resulting embeddings
(Tables~\ref{tab:con_camels}, \ref{tab:con_ocean}, and~\ref{tab:con_methane}).
For methane we report the +label version, read with the MLP probe; in the
driver-only version the constrained embeddings reach a seen-site $R^2$ of at
most 0.47.

\paragraph{Physical constraints help the most.}
In the river basins, the water balance, trained without any streamflow labels,
improves all three methods. Same-day NSE rises from 0.15 to 0.47 for the AE,
from 0.35 to 0.52 for JEPA, and from 0.12 to 0.52 for CEBRA-time, and the gain carries over to unseen basins. 
The outflow that the model decodes from
its own storage, again without labels, follows the timing of observed
streamflow: the median correlation is 0.61--0.63 on unseen basins. 
Overall, a simple conservation law is helpful 
to 
make the embedding track water
storage, but not always to correctly estimate the absolute amount of water. 

In the ocean dataset, the decoded-field penalties improve the physical consistency of model outputs. 
For JEPA, after incorporating the physical constraints, the
thermal-wind $R^2$ rises, 
the static-stability error falls 
and one-month forecasting skill rises. 
The decoder-only control shows how
much of this comes from the extra decoder alone: for JEPA, the decoder alone
reaches 0.64 / 0.60 / 0.27 and 1.2\%, so the physical penalty adds a clear gain on
top, mainly in the deeper layers. 
For CEBRA-time, the decoder alone already
gives 0.76 / 0.78 / 0.64 and 0.2\%, so here the gain comes from reconstruction,
not from the physical constraints. The AE, which already has a decoder, gets better physical consistency 
but
a less precise current state reconstruction 
and lower one-month forecasting
skill. 

For methane uptake prediction, the labels bring the accuracy and the physics fixes the responses.
Both physical constraints need a head that predicts uptake and is therefore trained on the observed uptake, so we first add such a head alone, without any physical term, as a label control. This head raises all three methods to 0.65--0.70 on seen and 0.48--0.51 on unseen sites, compared to embeddings learned without using labels. 
The monotonic penalty gives the same
accuracy (0.65--0.70 and 0.47--0.51) and makes the response to soil moisture
physically meaningful: more soil moisture lowers the predicted uptake in 99--100\% of
months, against 91--98\% with the head alone and 30--60\% without a head, so
the physical penalty adds consistency at no cost. The physics-structured head
works less well. 
The head itself reaches $R^2$ 0.60--0.62 on seen
but only 0.24--0.34 on unseen sites for AE and JEPA, and it fails for
CEBRA-time (0.09). Its elasticity to atmospheric CH$_4$ is 2.5--6.7, which is much higher than 1. 

\paragraph{Linear predictability is easy to get and rarely useful.}
The linear constraint reaches its own goal: in the ocean, a linear model then
predicts the next embedding almost perfectly. 
In the basins (CAMELS), however, the latent skill we measure
falls for all three methods (AE 0.66 to 0.24, JEPA 0.35 to 0.30, CEBRA-time
0.56 to 0.23). 
This constraint also provides limited help in downstream prediction tasks. 
In the basins, same-day NSE changes by
$+0.13$ (AE), $-0.19$ (JEPA), and $-0.10$ (CEBRA-time), while the
water balance improves all three. In the ocean dataset it hurts:
CEBRA-time with the linear constraint loses the thermal-wind balance completely
($R^2$ near 0), and its one-month skill falls to $-0.88$. For methane, latent
skill reaches 0.93--0.97, but the uptake information is lost for the AE
(seen-site $R^2$ 0.43 to 0.06) and reduced for JEPA (0.61 to 0.37), while
CEBRA-time keeps most of it (0.52 to 0.47). The constraint also
makes the embeddings much more fragile to embedding noise (basin AE: NSE
$-10$ to $-175$; CEBRA-time: $-0.25$ to $-65$). This is the
``predictable but useless'' failure of Section~\ref{sec:latent} again: the easiest way to make
the dynamics linear is to drop the parts of the state that are hard to predict.

\paragraph{The data do not support a strong $Q_{10}$ law.}
The learned $Q_{10}$ stays close to 1 in the basins (0.88--1.17), and for
methane it is 1.12--1.66, around the apparent $Q_{10}$ of the observed uptake
(1.25; standard deviation over seeds at most 0.02 in both systems). In other
words, the rate at which the embeddings change depends at most weakly on
temperature. The constraint mainly makes the trajectories steadier (TTC of the
basin AE 0.81 to 0.96), but it does not improve the tasks: for the basin AE
it lowers same-day NSE (0.15 to 0.12), and for methane it changes the seen-site
$R^2$ by at most 0.02. A $Q_{10}$ law may still hold
for single processes, such as evaporation or snowmelt, but it does not
describe the overall rate of change of a whole-system embedding.

\paragraph{Input robustness.}
The constraints barely change how the embeddings react to corrupted inputs:
embedding drift under 20\% missing time steps stays within 0.03--0.27 for every
constrained variant in both systems, about the same range as the unconstrained
encoders.

\begin{table}[t]
\centering
\caption{River basins (CAMELS): effect of training constraints. 
NSE of same-day streamflow (seen / unseen basins) and one day ahead; TTC;
latent skill of a linear latent forecaster; decoded NSE of the forecast
latent embedding for the next time step.}
\label{tab:con_camels}
\small
\setlength{\tabcolsep}{3pt}
\begin{tabular}{llcccccc}
\toprule
Method & Constraint & seen & unseen & $h=1$ & TTC & Lat. & Dec. \\
\midrule
AE & none & 0.15 & 0.11 & 0.13 & 0.81 & 0.66 & $-$0.06 \\
 & linear & 0.28 & 0.23 & 0.25 & 0.30 & 0.24 & $-$0.12 \\
 & physics & \textbf{0.47} & \textbf{0.39} & \textbf{0.38} & 0.55 & 0.14 & \textbf{$-$0.03} \\
 & $Q_{10}$ & 0.12 & 0.08 & 0.11 & 0.96 & 0.92 & $-$0.11 \\
\midrule
JEPA & none & 0.35 & 0.22 & 0.31 & $-$0.11 & 0.35 & \textbf{0.00} \\
 & linear & 0.15 & 0.08 & 0.16 & 0.10 & 0.30 & $-$0.17 \\
 & physics & \textbf{0.52} & \textbf{0.37} & \textbf{0.46} & $-$0.08 & 0.34 & $-$0.08 \\
 & $Q_{10}$ & 0.38 & 0.25 & 0.34 & $-$0.20 & 0.48 & $-$0.01 \\
\midrule
CEBRA-time & none & 0.12 & 0.03 & 0.11 & 0.71 & 0.56 & \textbf{$-$0.12} \\
 & linear & 0.02 & 0.00 & 0.02 & 0.31 & 0.23 & $-$0.22 \\
 & physics & \textbf{0.52} & \textbf{0.39} & \textbf{0.44} & 0.57 & 0.28 & $-$0.16 \\
 & $Q_{10}$ & 0.10 & 0.04 & 0.09 & 0.93 & 0.89 & $-$0.15 \\
\bottomrule
\end{tabular}
\end{table}

\begin{table}[t]
\centering
\caption{Ocean: effect of training constraints. 
RMSE of
the decoded temperature, forecast skill 1 and 3 months ahead, thermal-wind
$R^2$ (truth 0.81 / 0.84 / 0.67), share of clearly stable layer pairs decoded as
unstable, TTC, and latent skill. ``dec'': decoder without physical penalty.}
\label{tab:con_ocean}
\small
\setlength{\tabcolsep}{2.4pt}
\resizebox{\columnwidth}{!}{%
\begin{tabular}{llcccccccc}
\toprule
Method & Constr. & RMSE$_T$ & $h{=}1$ & $h{=}3$ & TW$_1$ & TW$_2$ & TW$_3$ & Stab.\% & TTC \\
\midrule
AE & none & 1.07 & 0.14 & 0.56 & 0.66 & 0.62 & 0.36 & 0.95 & 0.68 \\
 & linear & 1.10 & 0.08 & 0.55 & 0.72 & 0.65 & 0.32 & 0.51 & 0.69 \\
 & physics & 1.51 & 0.00 & 0.54 & \textbf{0.75} & \textbf{0.77} & \textbf{0.56} & \textbf{0.29} & 0.58 \\
\midrule
JEPA & none & 1.55 & $-$0.28 & 0.45 & 0.32 & 0.24 & $-$0.17 & 2.87 & 0.62 \\
 & dec & 0.54 & 0.18 & 0.46 & 0.64 & 0.60 & 0.27 & 1.18 & 0.60 \\
 & linear & 1.12 & $-$0.42 & 0.40 & 0.11 & 0.09 & $-$0.27 & 3.43 & 0.73 \\
 & physics & \textbf{0.51} & 0.18 & 0.46 & \textbf{0.77} & \textbf{0.76} & \textbf{0.58} & \textbf{0.38} & 0.50 \\
\midrule
CEBRA- & none & 1.71 & $-$0.40 & 0.41 & 0.36 & 0.20 & $-$0.33 & 2.57 & 0.55 \\
time & dec & \textbf{0.24} & \textbf{0.15} & 0.36 & \textbf{0.76} & \textbf{0.78} & \textbf{0.64} & \textbf{0.20} & 0.41 \\
 & linear & 0.84 & $-$0.88 & 0.25 & $-$0.03 & $-$0.08 & $-$0.06 & 5.22 & 0.80 \\
 & physics & 0.80 & 0.12 & 0.40 & 0.69 & 0.75 & 0.56 & 0.38 & 0.35 \\
\bottomrule
\end{tabular}}
\end{table}

\begin{table}[t]
\centering
\caption{Methane: effect of training constraints (+label version, MLP probe). $R^2$ of same-month uptake on seen and unseen sites and of
uptake three months ahead (seen); latent skill; M3: share of months where more
soil moisture lowers uptake; implied $Q_{10}$; M2: elasticity to atmospheric
CH$_4$ (theory 1). ``head'': head trained on uptake without a physical penalty;
``monotone'' and ``structured'': the two physical constraints. Seen-site and
$h{=}3$ columns and the checks use probes early-stopped on the latest training
year of the training sites; unseen-site columns, probes early-stopped on
validation sites.}
\label{tab:con_methane}
\small
\setlength{\tabcolsep}{2.4pt}
\resizebox{\columnwidth}{!}{%
\begin{tabular}{llccccccc}
\toprule
Method & Constr. & seen & unseen & $h{=}3$ & Lat. & M3 & $Q_{10}$ & M2 \\
\midrule
AE & none & 0.43 & 0.42 & 0.18 & 0.76 & 0.30 & 1.01 & $-$4.6 \\
 & linear & 0.06 & 0.10 & $-$0.00 & 0.97 & 0.18 & 1.03 & 0.3 \\
 & $Q_{10}$ & 0.41 & 0.40 & 0.14 & 0.94 & 0.27 & 0.99 & $-$4.3 \\
 & head & \textbf{0.69} & \textbf{0.51} & \textbf{0.41} & 0.36 & 0.98 & 1.13 & 4.7 \\
 & monotone & \textbf{0.69} & 0.50 & 0.37 & 0.37 & \textbf{1.00} & 1.12 & 4.8 \\
 & structured & 0.50 & 0.39 & 0.26 & 0.20 & 0.41 & 1.06 & 3.8 \\
\midrule
JEPA & none & 0.61 & 0.41 & 0.30 & 0.71 & 0.60 & 1.04 & $-$0.1 \\
 & linear & 0.37 & 0.21 & 0.19 & 0.93 & 0.46 & 1.03 & 3.9 \\
 & $Q_{10}$ & 0.60 & 0.41 & 0.32 & 0.79 & 0.57 & 1.05 & 0.2 \\
 & head & \textbf{0.70} & \textbf{0.51} & 0.49 & 0.57 & 0.91 & 1.09 & 2.9 \\
 & monotone & \textbf{0.70} & \textbf{0.51} & \textbf{0.50} & 0.57 & \textbf{0.99} & 1.09 & 2.7 \\
 & structured & 0.63 & 0.45 & 0.43 & 0.67 & 0.40 & 1.03 & 2.7 \\
\midrule
CEBRA- & none & 0.52 & 0.27 & \textbf{0.52} & 0.67 & 0.56 & 1.05 & $-$7.5 \\
time & linear & 0.47 & 0.15 & 0.50 & 0.96 & 0.48 & 1.05 & $-$1.6 \\
 & $Q_{10}$ & 0.50 & 0.23 & 0.48 & 0.78 & 0.61 & 1.06 & $-$7.0 \\
 & head & \textbf{0.65} & \textbf{0.48} & 0.39 & 0.36 & 0.96 & 1.12 & 8.1 \\
 & monotone & \textbf{0.65} & 0.47 & 0.39 & 0.36 & \textbf{0.99} & 1.12 & 7.9 \\
 & structured & 0.58 & 0.41 & 0.43 & 0.38 & 0.67 & 1.04 & 4.7 \\
\bottomrule
\end{tabular}}
\end{table}

\section{Conclusion}
\label{sec:conclusion}

Embeddings sit inside almost every ML model of an environmental system, and
many methods now offer them as standalone, reusable products. We built a
benchmark that checks whether such embeddings capture the state of the system,
using a weather-driven river system, a free-running ocean system, and sparse chamber
measurements of soil methane uptake. 
Based on our tests, self-supervised embeddings recover less
of the current river state than the operational National Water Model, and frozen time-series
foundation models recover very little. Which
embedding is best also depends on the forecasting lead time in downstream tasks: in the ocean task,  embeddings that
summarize the past year forecast best at three to six months but lose the
detail of the current month, and the state decoded from most self-supervised
 embeddings breaks the thermal-wind balance and static stability. 
Smooth latent dynamics that are easy to forecast do not guarantee a useful embedding, and some embeddings that look good on clean data become very fragile
under small perturbations. These results argue for evaluating scientific
embeddings with several kinds of tests at once, not with a single accuracy
score. 
Adding constraints during training helps only when the constraint is
physically relevant: a label-free water balance raises every method's streamflow skill
and makes the embedding track water
storage, and decoded-field laws repair the ocean physics. For methane uptake,
where the physical constraints need labels, the labels bring the accuracy and a
monotonic penalty makes the response to soil moisture physical at no cost. 

\paragraph{Limitations.}
We study three systems and a fixed embedding size for each ($d = 32$ for basins,
$d = 8$ for the ocean, $d = 16$ for methane). The performance may change with different embedding sizes. 
The ocean data are
a climate-model simulation, not observations, and our physical checks use a
subsampled grid with five depth levels. Foundation models are used frozen with
a PCA reduction and short ocean windows, while fine-tuning or longer contexts may help
improve these models. The river-basin physical constraint is a single-store water balance
without snow, which is a strong simplification in snowy basins. 
The methane drivers, including soil moisture, come from gridded products at a coarser scale rather
than from the chambers themselves, which limits how well site-level physics can
be tested. 

\bibliographystyle{ACM-Reference-Format}
\bibliography{refs}

@article{addor2017camels,
  title={The CAMELS data set: catchment attributes and meteorology for large-sample studies},
  author={Addor, Nans and Newman, Andrew J and Mizukami, Naoki and Clark, Martyn P},
  journal={Hydrology and Earth System Sciences},
  volume={21}, number={10}, pages={5293--5313}, year={2017}
}

@article{newman2015,
  title={Development of a large-sample watershed-scale hydrometeorological data set for the contiguous USA},
  author={Newman, Andrew J and Clark, Martyn P and Sampson, Kevin and others},
  journal={Hydrology and Earth System Sciences},
  volume={19}, number={1}, pages={209--223}, year={2015}
}

@article{zhang2024self,
  title={Self-supervised learning for time series analysis: Taxonomy, progress, and prospects},
  author={Zhang, Kexin and Wen, Qingsong and Zhang, Chaoli and Cai, Rongyao and Jin, Ming and Liu, Yong and Zhang, James Y and Liang, Yuxuan and Pang, Guansong and Song, Dongjin and others},
  journal={IEEE transactions on pattern analysis and machine intelligence},
  volume={46},
  number={10},
  pages={6775--6794},
  year={2024},
  publisher={IEEE}
}

@article{cheng2026agroflux,
  title={AgroFlux: A Spatial-Temporal Benchmark for Carbon and Nitrogen Flux Prediction in Agricultural Ecosystems},
  author={Cheng, Qi and Liu, Licheng and Zhang, Yao and Hong, Mu and Xie, Yiqun and Jia, Xiaowei},
  journal={arXiv preprint arXiv:2602.01614},
  year={2026}
}

@article{liu2022kgml,
  title={KGML-ag: a modeling framework of knowledge-guided machine learning to simulate agroecosystems: a case study of estimating N 2 O emission using data from mesocosm experiments},
  author={Liu, Licheng and Xu, Shaoming and Tang, Jinyun and Guan, Kaiyu and Griffis, Timothy J and Erickson, Matthew D and Frie, Alexander L and Jia, Xiaowei and Kim, Taegon and Miller, Lee T and others},
  journal={Geoscientific model development},
  volume={15},
  number={7},
  pages={2839--2858},
  year={2022},
  publisher={Copernicus Publications, G{\"o}ttingen, Germany}
}

@inproceedings{sun2026retrieval,
  title={Retrieval-Augmented Multi-scale Framework for County-Level Crop Yield Prediction Across Large Regions},
  author={Sun, Yiming and Cheng, Qi and Liu, Licheng and Yu, Runlong and Xie, Yiqun and Jia, Xiaowei},
  booktitle={Proceedings of the 2026 SIAM International Conference on Data Mining (SDM)},
  pages={783--796},
  year={2026},
  organization={SIAM}
}

@article{liu2024knowledge,
  title={Knowledge-guided machine learning can improve carbon cycle quantification in agroecosystems},
  author={Liu, Licheng and Zhou, Wang and Guan, Kaiyu and Peng, Bin and Xu, Shaoming and Tang, Jinyun and Zhu, Qing and Till, Jessica and Jia, Xiaowei and Jiang, Chongya and others},
  journal={Nature communications},
  volume={15},
  number={1},
  pages={357},
  year={2024},
  publisher={Nature Publishing Group UK, London}
}

@article{kratzert2023caravan,
  title={Caravan--A global community dataset for large-sample hydrology},
  author={Kratzert, Frederik and Nearing, Grey and Addor, Nans and others},
  journal={Scientific Data}, volume={10}, number={1}, pages={61}, year={2023}
}

@article{tran2025camelsh,
  title={{CAMELSH}: A Large-Sample Hourly Hydrometeorological Dataset and Attributes at Watershed-Scale for {CONUS}},
  author={Tran, V. N. and Xu, D. and Nguyen, T. V. and Kim, T. and Ivanov, V. Y.},
  journal={Scientific Data}, volume={12}, pages={1307}, year={2025}
}

@article{kratzert2018,
  title={Rainfall--runoff modelling using Long Short-Term Memory ({LSTM}) networks},
  author={Kratzert, Frederik and Klotz, Daniel and Brenner, Claire and Schulz, Karsten and Herrnegger, Mathew},
  journal={Hydrology and Earth System Sciences},
  volume={22}, number={11}, pages={6005--6022}, year={2018}
}

@article{kratzert2019,
  title={Towards learning universal, regional, and local hydrological behaviors via machine learning applied to large-sample datasets},
  author={Kratzert, Frederik and Klotz, Daniel and Shalev, Guy and Klambauer, G{\"u}nter and Hochreiter, Sepp and Nearing, Grey},
  journal={Hydrology and Earth System Sciences},
  volume={23}, number={12}, pages={5089--5110}, year={2019}
}

@article{nash1970,
  title={River flow forecasting through conceptual models part I---A discussion of principles},
  author={Nash, J. E. and Sutcliffe, J. V.},
  journal={Journal of Hydrology}, volume={10}, number={3}, pages={282--290}, year={1970}
}

@article{gupta2009,
  title={Decomposition of the mean squared error and {NSE} performance criteria: Implications for improving hydrological modelling},
  author={Gupta, Hoshin V and Kling, Harald and Yilmaz, Koray K and Martinez, Guillermo F},
  journal={Journal of Hydrology}, volume={377}, number={1-2}, pages={80--91}, year={2009}
}

@article{yilmaz2008,
  title={A process-based diagnostic approach to model evaluation: Application to the {NWS} distributed hydrologic model},
  author={Yilmaz, Koray K and Gupta, Hoshin V and Wagener, Thorsten},
  journal={Water Resources Research}, volume={44}, number={9}, year={2008}
}

@misc{nwm,
  title={The National Water Model},
  author={{NOAA Office of Water Prediction}},
  howpublished={\url{https://water.noaa.gov/about/nwm}}, year={2023}
}

@article{nearing2024,
  title={Global prediction of extreme floods in ungauged watersheds},
  author={Nearing, Grey and Cohen, Deborah and Dube, Vusumuzi and others},
  journal={Nature}, volume={627}, pages={559--563}, year={2024}
}

@article{lam2023graphcast,
  title={Learning skillful medium-range global weather forecasting},
  author={Lam, Remi and Sanchez-Gonzalez, Alvaro and Willson, Matthew and others},
  journal={Science}, volume={382}, number={6677}, pages={1416--1421}, year={2023}
}

@article{bi2023pangu,
  title={Accurate medium-range global weather forecasting with {3D} neural networks},
  author={Bi, Kaifeng and Xie, Lingxi and Zhang, Hengheng and Chen, Xin and Gu, Xiaotao and Tian, Qi},
  journal={Nature}, volume={619}, pages={533--538}, year={2023}
}

@inproceedings{nguyen2023climax,
  title={{ClimaX}: A foundation model for weather and climate},
  author={Nguyen, Tung and Brandstetter, Johannes and Kapoor, Ashish and Gupta, Jayesh K and Grover, Aditya},
  booktitle={International Conference on Machine Learning (ICML)}, year={2023}
}

@article{bodnar2025aurora,
  title={A foundation model for the {Earth} system},
  author={Bodnar, Cristian and Bruinsma, Wessel P and Lucic, Ana and others},
  journal={Nature}, year={2025}
}

@article{karpatne2017tgds,
  title={Theory-guided data science: A new paradigm for scientific discovery from data},
  author={Karpatne, Anuj and Atluri, Gowtham and Faghmous, James H and others},
  journal={IEEE Transactions on Knowledge and Data Engineering}, volume={29}, number={10}, pages={2318--2331}, year={2017}
}

@article{jia2021pgrnn,
  title={Physics-guided machine learning for scientific discovery: An application in simulating lake temperature profiles},
  author={Jia, Xiaowei and Willard, Jared and Karpatne, Anuj and others},
  journal={ACM/IMS Transactions on Data Science}, volume={2}, number={3}, year={2021}
}

@article{raissi2019pinn,
  title={Physics-informed neural networks: A deep learning framework for solving forward and inverse problems involving nonlinear partial differential equations},
  author={Raissi, Maziar and Perdikaris, Paris and Karniadakis, George E},
  journal={Journal of Computational Physics}, volume={378}, pages={686--707}, year={2019}
}

@article{karniadakis2021,
  title={Physics-informed machine learning},
  author={Karniadakis, George Em and Kevrekidis, Ioannis G and Lu, Lu and Perdikaris, Paris and Wang, Sifan and Yang, Liu},
  journal={Nature Reviews Physics}, volume={3}, pages={422--440}, year={2021}
}

@article{shen2023differentiable,
  title={Differentiable modelling to unify machine learning and physical models for geosciences},
  author={Shen, Chaopeng and Appling, Alison P and Gentine, Pierre and others},
  journal={Nature Reviews Earth \& Environment}, volume={4}, pages={552--567}, year={2023}
}

@inproceedings{kingma2014vae,
  title={Auto-encoding variational {Bayes}},
  author={Kingma, Diederik P and Welling, Max},
  booktitle={International Conference on Learning Representations (ICLR)}, year={2014}
}

@inproceedings{chen2020simclr,
  title={A simple framework for contrastive learning of visual representations},
  author={Chen, Ting and Kornblith, Simon and Norouzi, Mohammad and Hinton, Geoffrey},
  booktitle={International Conference on Machine Learning (ICML)}, year={2020}
}

@inproceedings{yue2022ts2vec,
  title={{TS2Vec}: Towards universal representation of time series},
  author={Yue, Zhihan and Wang, Yujing and Duan, Juanyong and others},
  booktitle={AAAI Conference on Artificial Intelligence}, volume={36}, pages={8980--8987}, year={2022}
}

@inproceedings{woo2022cost,
  title={{CoST}: Contrastive learning of disentangled seasonal-trend representations for time series forecasting},
  author={Woo, Gerald and Liu, Chenghao and Sahoo, Doyen and Kumar, Akshat and Hoi, Steven},
  booktitle={International Conference on Learning Representations (ICLR)}, year={2022}
}

@article{schneider2023cebra,
  title={Learnable latent embeddings for joint behavioural and neural analysis},
  author={Schneider, Steffen and Lee, Jin Hwa and Mathis, Mackenzie Weygandt},
  journal={Nature}, volume={617}, pages={360--368}, year={2023}
}

@inproceedings{assran2023ijepa,
  title={Self-supervised learning from images with a joint-embedding predictive architecture},
  author={Assran, Mahmoud and Duval, Quentin and Misra, Ishan and others},
  booktitle={IEEE/CVF Conference on Computer Vision and Pattern Recognition (CVPR)}, year={2023}
}

@article{balestriero2025lejepa,
  title={{LeJEPA}: Provable and scalable self-supervised learning without the heuristics},
  author={Balestriero, Randall and LeCun, Yann},
  journal={arXiv preprint arXiv:2511.08544}, year={2025}
}

@inproceedings{shi2025timemoe,
  title={{Time-MoE}: Billion-scale time series foundation models with mixture of experts},
  author={Shi, Xiaoming and Wang, Shiyu and Nie, Yuqi and others},
  booktitle={International Conference on Learning Representations (ICLR)}, year={2025}
}

@misc{ansari2025chronos2,
  title={{Chronos-2}: From univariate to universal forecasting},
  author={Ansari, Abdul Fatir and others},
  howpublished={Technical report, Amazon}, year={2025}
}

@inproceedings{gorishniy2021fttransformer,
  title={Revisiting deep learning models for tabular data},
  author={Gorishniy, Yury and Rubachev, Ivan and Khrulkov, Valentin and Babenko, Artem},
  booktitle={Advances in Neural Information Processing Systems (NeurIPS)}, year={2021}
}

@inproceedings{liu2024itransformer,
  title={{iTransformer}: Inverted transformers are effective for time series forecasting},
  author={Liu, Yong and Hu, Tengge and Zhang, Haoran and others},
  booktitle={International Conference on Learning Representations (ICLR)}, year={2024}
}

@article{lusch2018koopman,
  title={Deep learning for universal linear embeddings of nonlinear dynamics},
  author={Lusch, Bethany and Kutz, J Nathan and Brunton, Steven L},
  journal={Nature Communications}, volume={9}, pages={4950}, year={2018}
}

@article{proctor2016dmdc,
  title={Dynamic mode decomposition with control},
  author={Proctor, Joshua L and Brunton, Steven L and Kutz, J Nathan},
  journal={SIAM Journal on Applied Dynamical Systems}, volume={15}, number={1}, pages={142--161}, year={2016}
}

@article{roquet2015eos,
  title={Defining a simplified yet ``realistic'' equation of state for seawater},
  author={Roquet, Fabien and Madec, Gurvan and Brodeau, Laurent and Nycander, Jonas},
  journal={Journal of Physical Oceanography}, volume={45}, number={10}, pages={2564--2579}, year={2015}
}

@article{brady2019icesm,
  title={The connected isotopic water cycle in the {Community Earth System Model} version 1},
  author={Brady, Esther and Stevenson, Samantha and Bailey, David and others},
  journal={Journal of Advances in Modeling Earth Systems}, volume={11}, pages={2547--2566}, year={2019}
}

@article{davidson2006q10,
  title={Temperature sensitivity of soil carbon decomposition and feedbacks to climate change},
  author={Davidson, Eric A and Janssens, Ivan A},
  journal={Nature}, volume={440}, pages={165--173}, year={2006}
}

@inproceedings{venna2001trust,
  title={Neighborhood preservation in nonlinear projection methods: An experimental study},
  author={Venna, Jarkko and Kaski, Samuel},
  booktitle={International Conference on Artificial Neural Networks (ICANN)}, year={2001}
}

@article{alain2016probes,
  title={Understanding intermediate layers using linear classifier probes},
  author={Alain, Guillaume and Bengio, Yoshua},
  journal={arXiv preprint arXiv:1610.01644}, year={2016}
}

@article{zhai2019vtab,
  title={A large-scale study of representation learning with the visual task adaptation benchmark},
  author={Zhai, Xiaohua and Puigcerver, Joan and Kolesnikov, Alexander and others},
  journal={arXiv preprint arXiv:1910.04867}, year={2019}
}

@inproceedings{muennighoff2023mteb,
  title={{MTEB}: Massive text embedding benchmark},
  author={Muennighoff, Niklas and Tazi, Nouamane and Magne, Lo{\"i}c and Reimers, Nils},
  booktitle={Conference of the European Chapter of the Association for Computational Linguistics (EACL)}, year={2023}
}

@article{ridgwell1999,
  author  = {Ridgwell, Andy J. and Marshall, Stuart J. and Gregson, Keith},
  title   = {Consumption of atmospheric methane by soils: A process-based model},
  journal = {Global Biogeochemical Cycles},
  volume  = {13},
  number  = {1},
  pages   = {59--70},
  year    = {1999}
}

@article{millington1961,
  author  = {Millington, R. J. and Quirk, J. P.},
  title   = {Permeability of porous solids},
  journal = {Transactions of the Faraday Society},
  volume  = {57},
  pages   = {1200--1207},
  year    = {1961}
}

@article{oh2026soilsink,
  author = {Oh, Youmi and Liu, Licheng and Lee, Jaehyun and Bruhwiler, Lori and Lan, Xin and Michel, Sylvia and Basu, Sourish and Miller, John B. and Zhu, Qing and Malone, Sparkle and others},
  title = {Revising the magnitude and trends of the global methane soil sink with process-based, machine-learning, and atmospheric inversion modeling approaches},
  journal = {Journal of Geophysical Research: Biogeosciences},
  volume = {131},
  number = {7},
  pages = {e2025JG009668},
  year = {2026}
}

@misc{lee2026soilch4data,
  author = {Lee, Jaehyun and Oh, Youmi and Liu, Licheng},
  title = {Global Compilation of Soil Methane Uptake Measurements from 1984 to 2018},
  howpublished = {Dataset associated with ``Estimation of Global Methane Soil Sink Using Synthesized Datasets and Knowledge-Guided Machine Learning''},
  doi = {10.15485/3377679},
  year = {2026}
}

@misc{virkkala2025abcflux,
  author = {Virkkala, A.-M. and Wargowsky, I. and Vogt, J. and Kuhn, M. and Madaan, S. and O'Keefe, R. and Windholz, T. and others},
  title = {{ABCFlux} v2: {Arctic-Boreal} {CO$_2$} and {CH$_4$} In-Situ Flux and Environmental Data},
  howpublished = {ORNL DAAC},
  doi = {10.3334/ORNLDAAC/2448},
  year = {2025}
}

@article{hersbach2020era5,
  author = {Hersbach, Hans and Bell, Bill and Berrisford, Paul and Hirahara, Shoji and Hor{\'a}nyi, Andr{\'a}s and Mu{\~n}oz-Sabater, Joaqu{\'i}n and Nicolas, Julien and Peubey, Carole and Radu, Raluca and Schepers, Dinand and others},
  title = {The {ERA5} global reanalysis},
  journal = {Quarterly Journal of the Royal Meteorological Society},
  volume = {146},
  number = {730},
  pages = {1999--2049},
  year = {2020}
}

@article{rasp2020weatherbench,
  author = {Rasp, Stephan and Dueben, Peter D. and Scher, Sebastian and Weyn, Jonathan A. and Mouatadid, Soukayna and Thuerey, Nils},
  title = {{WeatherBench}: A benchmark data set for data-driven weather forecasting},
  journal = {Journal of Advances in Modeling Earth Systems},
  volume = {12},
  number = {11},
  pages = {e2020MS002203},
  year = {2020}
}

@article{rasp2024weatherbench2,
  author = {Rasp, Stephan and Hoyer, Stephan and Merose, Alexander and Langmore, Ian and Battaglia, Peter and Russell, Tyler and Sanchez-Gonzalez, Alvaro and Yang, Vivian and Carver, Rob and Agrawal, Shreya and others},
  title = {{WeatherBench 2}: A benchmark for the next generation of data-driven global weather models},
  journal = {Journal of Advances in Modeling Earth Systems},
  volume = {16},
  number = {6},
  pages = {e2023MS004019},
  year = {2024}
}

@article{watsonparris2022climatebench,
  author = {Watson-Parris, Duncan and Rao, Yuhan and Olivi{\'e}, Dirk and Seland, {\O}yvind and Nowack, Peer and Camps-Valls, Gustau and Stier, Philip and Bouabid, Shahine and Dewey, Maura and Fons, Emilie and others},
  title = {{ClimateBench} v1.0: A benchmark for data-driven climate projections},
  journal = {Journal of Advances in Modeling Earth Systems},
  volume = {14},
  number = {10},
  pages = {e2021MS002954},
  year = {2022}
}

@article{reichstein2019deep,
  author = {Reichstein, Markus and Camps-Valls, Gustau and Stevens, Bjorn and Jung, Martin and Denzler, Joachim and Carvalhais, Nuno and Prabhat},
  title = {Deep learning and process understanding for data-driven {Earth} system science},
  journal = {Nature},
  volume = {566},
  pages = {195--204},
  year = {2019}
}

@article{beucler2021enforcing,
  author = {Beucler, Tom and Pritchard, Michael and Rasp, Stephan and Ott, Jordan and Baldi, Pierre and Gentine, Pierre},
  title = {Enforcing analytic constraints in neural networks emulating physical systems},
  journal = {Physical Review Letters},
  volume = {126},
  number = {9},
  pages = {098302},
  year = {2021}
}

@book{budyko1974,
  author    = {Budyko, Mikhail I.},
  title     = {Climate and Life},
  publisher = {Academic Press},
  address   = {New York},
  year      = {1974}
}

@article{frame2022extreme,
  author = {Frame, Jonathan M. and Kratzert, Frederik and Klotz, Daniel and Gauch, Martin and Shalev, Guy and Gilon, Oren and Qualls, Logan M. and Gupta, Hoshin V. and Nearing, Grey S.},
  title = {Deep learning rainfall--runoff predictions of extreme events},
  journal = {Hydrology and Earth System Sciences},
  volume = {26},
  number = {13},
  pages = {3377--3392},
  year = {2022}
}

@inproceedings{cheng2026llm,
  title={Llm-based evaluation policy extraction for ecological modeling},
  author={Cheng, Qi and Liu, Licheng and Chen, Yixuan and Zhu, Qing and Yu, Runlong and Jin, Zhenong and Xie, Yiqun and Jia, Xiaowei},
  booktitle={Proceedings of the 32nd ACM SIGKDD Conference on Knowledge Discovery and Data Mining V. 2},
  pages={10704--10715},
  year={2026}
}

@article{willard2022integrating,
  author = {Willard, J. and Jia, X. and Xu, S. and Steinbach, M. and Kumar, V.},
  title = {Integrating scientific knowledge with machine learning for engineering and environmental systems},
  journal = {ACM Computing Surveys},
  volume = {55},
  number = {4},
  pages = {1--37},
  year = {2022}
}

@inproceedings{chen2022pgmeta,
  author = {Chen, S. and Zwart, J. A. and Jia, X.},
  title = {Physics-guided graph meta learning for predicting water temperature and streamflow in stream networks},
  booktitle = {Proceedings of the 28th ACM SIGKDD Conference on Knowledge Discovery and Data Mining (KDD)},
  year = {2022}
}

@article{liu2024kgml,
  author = {Liu, L. and Zhou, W. and Guan, K. and Peng, B. and Xu, S. and Tang, J. and Zhu, Q. and Till, J. and Jia, X. and Jiang, C. and others},
  title = {Knowledge-guided machine learning can improve carbon cycle quantification in agroecosystems},
  journal = {Nature Communications},
  volume = {15},
  number = {1},
  pages = {357},
  year = {2024}
}

@inproceedings{yu2025pgfm,
  author = {Yu, R. and Qiu, C. and Ladwig, R. and Hanson, P. and Xie, Y. and Jia, X.},
  title = {Physics-guided foundation model for scientific discovery: An application to aquatic science},
  booktitle = {Proceedings of the AAAI Conference on Artificial Intelligence},
  volume = {39},
  number = {27},
  year = {2025}
}

@inproceedings{sun2026xmethanewet,
  author = {Sun, Y. and Chen, S. and Chen, S. and Qiu, C. and Liu, L. and Oh, Y. and Malone, S. L. and McNicol, G. and Zhuang, Q. and Smith, C. and others},
  title = {{X-MethaneWet}: A cross-scale global wetland methane emission benchmark dataset for advancing science discovery with {AI}},
  booktitle = {Proceedings of the 32nd ACM SIGKDD Conference on Knowledge Discovery and Data Mining (KDD)},
  pages = {2782--2793},
  year = {2026}
}

@article{sun2026evobench,
  author = {Sun, Y. and Zhang, Y. and Cheng, Q. and Fan, Y. and Yu, R. and Xie, Y. and Jia, X.},
  title = {{EvoBench}: An evolving, diagnostic benchmark framework for environmental modeling},
  journal = {arXiv preprint arXiv:2610.35464},
  year = {2026}
}

@inproceedings{ghosh2022robust,
  author = {Ghosh, R. and Renganathan, A. and Tayal, K. and Li, X. and Khandelwal, A. and Jia, X. and Duffy, C. and others},
  title = {Robust inverse framework using knowledge-guided self-supervised learning: An application to hydrology},
  booktitle = {Proceedings of the 28th ACM SIGKDD Conference on Knowledge Discovery and Data Mining (KDD)},
  year = {2022}
}

@inproceedings{yu2025fmsurvey,
  author = {Yu, R. and Chen, S. and Xie, Y. and Jia, X.},
  title = {A survey of foundation models for environmental science},
  booktitle = {Pacific-Asia Conference on Knowledge Discovery and Data Mining (PAKDD)},
  pages = {39--57},
  year = {2025}
}

@article{willard2025unmonitored,
  author = {Willard, J. D. and Varadharajan, C. and Jia, X. and Kumar, V.},
  title = {Time series predictions in unmonitored sites: A survey of machine learning techniques in water resources},
  journal = {Environmental Data Science},
  volume = {4},
  pages = {e7},
  year = {2025}
}

@inproceedings{tayal2023koopman,
  author = {Tayal, K. and Renganathan, A. and Ghosh, R. and Jia, X. and Kumar, V.},
  title = {Koopman invertible autoencoder: Leveraging forward and backward dynamics for temporal modeling},
  booktitle = {IEEE International Conference on Data Mining (ICDM)},
  pages = {588--597},
  year = {2023}
}

@inproceedings{karpatne2026kgml,
  author = {Karpatne, A. and Jia, X. and Kumar, V.},
  title = {Knowledge-guided machine learning: A paradigm shift in {AI} for science},
  booktitle = {Proceedings of the AAAI Conference on Artificial Intelligence},
  volume = {40},
  number = {46},
  year = {2026}
}

@inproceedings{wang2026carbonglobe,
  author = {Wang, Z. and Ma, L. and Hurtt, G. and Jia, X. and Li, Y. and Li, R. and Li, Z. and Xu, S. and Xie, Y.},
  title = {{CarbonGlobe}: A global-scale, multi-decade dataset and benchmark for carbon forecasting in forest ecosystems},
  booktitle = {Advances in Neural Information Processing Systems},
  volume = {38},
  year = {2026}
}

@inproceedings{luo2025retrieve,
  author = {Luo, S. and Yu, R. and Qiu, C. and Ghosh, R. and Ladwig, R. and Hanson, P. C. and Xie, Y. and Jia, X.},
  title = {Learning to retrieve for environmental knowledge discovery: An augmentation-adaptive self-supervised learning framework},
  booktitle = {IEEE International Conference on Data Mining (ICDM)},
  pages = {527--536},
  year = {2025}
}

@article{li2022regionalization,
  author = {Li, X. and Khandelwal, A. and Jia, X. and Cutler, K. and Ghosh, R. and Renganathan, A. and Xu, S. and others},
  title = {Regionalization in a global hydrologic deep learning model: From physical descriptors to random vectors},
  journal = {Water Resources Research},
  volume = {58},
  number = {8},
  pages = {e2021WR031794},
  year = {2022}
}

@inproceedings{chen2023extreme,
  author = {Chen, S. and Kalanat, N. and Topp, S. and Sadler, J. and Xie, Y. and Jiang, Z. and Jia, X.},
  title = {Meta-transfer-learning for time series data with extreme events: An application to water temperature prediction},
  booktitle = {Proceedings of the 32nd ACM International Conference on Information and Knowledge Management (CIKM)},
  year = {2023}
}

\appendix
\section{What Each Embedding Can See in Time}
\label{app:temporal}

Table~\ref{tab:temporal} lists how much past information each embedding of time
$t$ uses. No embedding uses any data after time $t$. Some methods use later time
steps as \emph{training targets} (CEBRA-time uses the next step as a positive
pair; JEPA predicts later embeddings; the Forecast model predicts later streamflow or uptake),
but the trained encoder that produces $z_t$ reads only data up to $t$. 

\begin{table}[h]
\centering
\caption{Past information used by the embedding of time $t$.}
\label{tab:temporal}
\small
\setlength{\tabcolsep}{3pt}
\begin{tabular}{p{2.6cm}p{2.6cm}p{2.4cm}}
\toprule
Embedding & River basins & Ocean \\
\midrule
Raw (single) & day $t$ only & month $t$ only \\
Raw & day $t$ plus the 365-day mean & month $t$ plus the 12-month mean \\
Other embeddings & last 365 days & last 12 months \\
Time-MoE & at least 365 days (up to about 1{,}390, see below) & last 12 months \\
Chronos-2 & last 365 days & last 12 months \\
``+Q'' embeddings & as above, plus streamflow up to day $t-1$ & -- \\
Forecast & 365 days of weather and streamflow up to $t-1$, plus static attributes & -- \\
\bottomrule
\end{tabular}
\end{table}

One exception is that 
Time-MoE for basins is run on long
segments of each series with 365 days of extra context in front of each
segment. It is a causal model, so each day still sees only its past. As a result, 
different days see between 365 and about 1{,}390 days of history, which could be more
than the other methods.

\section{Implementation Details}
\label{app:impl}

\paragraph{Encoders.}
The shared encoder is a one-layer GRU whose last
hidden state is mapped to the embedding (hidden size 96 for basins, 64 for the
ocean). CoST uses its official encoder (dilated convolutions; kernels 1--128 and
depth 10 for basins, kernels 1--8 and depth 4 for the 12-month ocean windows).
FieldTF uses two Transformer layers.

\paragraph{Training.}
River-basin encoders are trained on the training basins and years with Adam
for a fixed budget without checkpoint selection. 
Ocean encoders
are trained for up to 50 epochs on 600 training months $\times$ 2{,}000 random
points per month, and the epoch with the lowest validation loss is kept. 
Methane encoders are trained for a fixed
30 epochs at batch 256 without checkpoint selection. 
Time-MoE and Chronos-2 read each of the input
channels of the 12-month window. CEBRA uses cosine similarity with
temperature 1. JEPA uses the official SIGReg implementation (Epps--Pulley test,
17 points, 1{,}024 slices) with weight 0.05 and batch 256. Time-MoE (50M) and
Chronos-2 are run in bfloat16 with pinned model revisions; their features are
reduced to $d$ dimensions with PCA (Chronos-2 features are standardized first).

\paragraph{Constraints.}
The linear model starts at $K = I$, $c = 0$, $B = 0$. The water-balance heads
start at $a = 1$~mm/day and $b = 1 + \mathrm{softplus}(0)$. $Q_{10}$ starts at 2.
Ocean stencils are drawn from 200 training months and 40 validation months
(256 stencils per month) with their own random generator, so the main training
samples are identical across all runs.


\begin{table}[h]
\centering
\caption{River basins (CAMELS): probe-free metrics of window embeddings ($d = 32$; test
years of all 509 basins; mean over seeds). Dim.: effective dimension.
Trust.: trustworthiness. Season nbr.: season agreement of neighbors. Season dir.
and Key dir.: season and streamflow directions. NSE: same-day streamflow (seen
basins, Table~\ref{tab:camels}). 
$^\dagger$uses streamflow in training.}
\label{tab:probefree_camels}
\small
\setlength{\tabcolsep}{3pt}
\begin{tabular}{lcccccc}
\toprule
Embedding & Dim. & Trust. & Season nbr. & Season dir. & Key dir. & NSE \\
\midrule
Raw & 8.4 & 0.96 & 0.36 & 0.85 & 0.50 & 0.17 \\
PCA & 30.3 & 0.78 & 0.77 & 0.33 & 0.27 & 0.08 \\
AE & 9.3 & 0.79 & 0.72 & 0.98 & 0.67 & 0.16 \\
VAE & 8.8 & 0.74 & 0.26 & 0.50 & 0.33 & 0.28 \\
TS2Vec & 22.3 & 0.76 & 0.85 & 0.62 & 0.36 & $-$0.02 \\
FieldTF & 11.2 & 0.70 & 0.66 & 0.90 & 0.58 & $-$0.24 \\
CEBRA-time & 30.6 & 0.78 & 0.63 & 0.15 & 0.14 & 0.12 \\
CoST & 8.4 & 0.82 & 0.69 & 0.82 & 0.58 & 0.20 \\
JEPA & 23.6 & 0.94 & 0.47 & 0.37 & 0.37 & 0.34 \\
Time-MoE & 27.6 & 0.93 & 0.78 & 0.28 & 0.25 & 0.10 \\
Chronos-2 & 29.9 & 0.83 & 0.76 & 0.28 & 0.32 & 0.17 \\
\midrule
CEBRA-delta$^\dagger$ & 2.0 & 0.68 & 0.21 & 0.29 & 0.44 & 0.56 \\
\bottomrule
\end{tabular}
\end{table}

\begin{table}[h]
\centering
\caption{Ocean (iCESM): probe-free metrics ($d = 8$; random points of all ocean cells,
held-out cells included, over a contiguous stretch of test years; mean over
 seeds). 
 Key dir.: direction
of the temperature anomaly. RMSE$_T$ and the one- and three-month skill are from
Table~\ref{tab:ocean}. 
$^\dagger$uses the next month's state in
training.}
\label{tab:probefree_ocean}
\small
\setlength{\tabcolsep}{2.4pt}
\resizebox{\columnwidth}{!}{%
\begin{tabular}{lcccccccc}
\toprule
 & & & Season & Season & Key & RMSE$_T$ & \multicolumn{2}{c}{Skill} \\
\cmidrule(lr){8-9}
Embedding & Dim. & Trust. & nbr. & dir. & dir. & ($^\circ$C) & 1 & 3 \\
\midrule
Raw (single) & 4.4 & 1.00 & 0.05 & 0.01 & 0.38 & 0.03 & 0.14 & 0.29 \\
Raw & 4.7 & 1.00 & 0.05 & 0.01 & 0.34 & 0.04 & 0.21 & 0.47 \\
PCA & 7.7 & 0.94 & 0.05 & 0.00 & 0.19 & 1.55 & $-$0.06 & 0.54 \\
AE & 3.1 & 0.96 & 0.07 & 0.01 & 0.35 & 1.09 & 0.13 & 0.56 \\
VAE & 7.8 & 0.93 & 0.09 & 0.01 & 0.10 & 1.07 & 0.12 & 0.56 \\
TS2Vec & 7.1 & 0.94 & 0.05 & 0.01 & 0.04 & 0.75 & $-$0.23 & 0.26 \\
FieldTF & 3.7 & 0.78 & 0.02 & 0.04 & 0.14 & 4.57 & $-$2.23 & $-$0.31 \\
CEBRA-time & 7.9 & 0.93 & 0.00 & 0.01 & 0.04 & 1.77 & $-$0.40 & 0.41 \\
CoST & 1.6 & 0.89 & 0.03 & 0.02 & 0.25 & 2.23 & $-$1.29 & 0.05 \\
JEPA & 7.9 & 0.93 & 0.07 & 0.03 & 0.07 & 1.33 & $-$0.28 & 0.45 \\
Time-MoE & 7.8 & 0.98 & 0.05 & 0.02 & 0.12 & 0.82 & 0.07 & 0.35 \\
Chronos-2 & 8.0 & 0.56 & 0.03 & 0.02 & 0.46 & 6.48 & $-$5.89 & $-$1.72 \\
\midrule
CEBRA-delta$^\dagger$ & 6.9 & 0.96 & 0.04 & 0.01 & 0.03 & 0.94 & 0.11 & 0.38 \\
\bottomrule
\end{tabular}}
\end{table}

\section{Probe-Free Metrics}
\label{app:probefree}

Tables~\ref{tab:probefree_camels} and~\ref{tab:probefree_ocean} report the
probe-free metrics of Section~\ref{sec:tests} for the window embeddings. 
The two systems behave differently. In the ocean, trustworthiness follows the
accuracy of the current state: over the 13 embeddings, its Spearman correlation
is $-0.90$ with the temperature error and 0.91 with the one-month forecasting skill, and
Chronos-2, whose neighborhoods agree least with the inputs (0.56), also has the
largest error. Season agreement of neighbors is small for every ocean embedding
(at most 0.09) but still follows the three- and six-month skill (correlation
0.75). In the river basins, none of these metrics tracks the streamflow prediction skill
(e.g., the Spearman correlation with same-day NSE between $-0.12$ and 0.16 for
trustworthiness). 
The embeddings whose neighbors share the season are among the weakest (TS2Vec
0.85, Time-MoE 0.78), while the best ones have neighbors from different seasons
(CEBRA-delta 0.21, VAE 0.26, JEPA 0.47). 
A likely reason is that an embedding that groups days
by season mainly encodes the calendar, whereas streamflow depends on storms and stored water,
which cut across seasons. Effective dimension is not related to skill in either
system: the best river embedding, CEBRA-delta, uses only about 2 of its 32
dimensions, while PCA, CEBRA-time, and Chronos-2 use about 30. The season
direction is close to 0 for every ocean embedding (at most 0.04), probably because the
seasonal cycle differs between depths and regions. 


\end{document}